\documentclass[letterpaper]{article}
\usepackage[preprint]{aaai2027}  
\usepackage[hyphens]{url}  
\usepackage{graphicx} 
\usepackage{booktabs}
\usepackage{multirow}
\usepackage[table]{xcolor}
\usepackage{array}
\usepackage{pifont}
\definecolor{propband}{RGB}{222,234,248}
\definecolor{opensourceband}{RGB}{249,235,214}
\definecolor{medicalband}{RGB}{226,240,229}
\definecolor{agentband}{RGB}{234,226,246}
\definecolor{oursband}{RGB}{218,231,250}
\definecolor{oursrow}{RGB}{240,246,255}

\definecolor{bestcell}{RGB}{244,190,180}
\definecolor{secondcell}{RGB}{250,222,218}

\newcommand{\best}[1]{\cellcolor{bestcell}\textbf{#1}}
\newcommand{\second}[1]{\cellcolor{secondcell}\underline{#1}}

\usepackage{natbib}  
\usepackage{amsmath}
\usepackage{amssymb}
\usepackage{caption} 
\usepackage{algorithm}
\usepackage{algorithmic}

\usepackage{newfloat}
\usepackage{listings}
\DeclareCaptionStyle{ruled}{labelfont=normalfont,labelsep=colon,strut=off} 
\floatstyle{ruled}
\newfloat{listing}{tb}{lst}{}
\floatname{listing}{Listing}

\usepackage{booktabs}

\title{FineDent: Findings-Centric Dental Vision-Language Representations through Joint Understanding and Generation}
\author{
    Jiyao Yang,
    Yutong Xie,
    Ian Reid
}
\affiliations{
    Mohamed bin Zayed University of Artificial Intelligence
}

\begin{document}

\maketitle

\begin{abstract}
Recent dental multimodal large language models (MLLMs) have shown promising performance in panoramic radiograph interpretation, yet training with answer-level supervision on full images may favor coarse global correlations and dataset priors over subtle lesion-specific evidence, particularly when abnormalities occupy only a small image region. 
To address this limitation, we introduce \textbf{FineDent}, a curriculum-based framework that integrates dental knowledge initialization, joint understanding--generation learning, and progressive diagnostic reinforcement learning. In particular, 
within the joint learning stage, finding-conditioned generation complements multimodal understanding by explicitly modeling pathology-specific radiographic appearances and same-anatomy visual changes, while diagnostic readback transfers this knowledge to the native understanding pathway.
Besides, existing dental benchmarks largely rely on full-image QA, leaving it unclear whether models truly learn finding-specific radiographic patterns. We therefore introduce \textbf{OralDiag}, a new benchmark comprising 481 open-ended questions from 406 panoramic-radiograph groups across two complementary tracks: a localized-evidence track evaluating finding recognition and visual-evidence interpretation, and a clinical-context track evaluating case-level diagnostic reasoning. 
FineDent achieves an overall score of \textbf{57.40} on MMOral-OPG, outperforming the strongest baseline by \textbf{12.05} points. On OralDiag, it scores \textbf{45.95} across all questions and \textbf{54.31} on the localized-evidence track, ranking first among the evaluated open-weight models on both measures.

\end{abstract}

\section{Introduction}

Oral diseases affect more than 3.5 billion people worldwide and impose a substantial public health burden~\cite{peres2019oral,gbd2020global}. Panoramic radiography, or orthopantomography (OPG), is widely used for dental screening and assessment because it provides a comprehensive view of the dentition, jaws, and supporting structures in a single acquisition~\cite{estrela2008accuracy,kim2021fundamentals}. However, interpreting panoramic radiographs requires substantial clinical expertise and can be labor-intensive in large-scale screening settings~\cite{hegde2023factors}. Reliable AI assistance must therefore recognize subtle local findings, associate them with the correct anatomical structures, and integrate them with patient-specific clinical information.

Recent multimodal large language models (MLLMs) have shown promising capabilities in dental image understanding and diagnostic reasoning~\cite{hao2026towards,fan2026oralgpt}. 
However, most dental MLLMs are optimized with response-level supervision, where the learning objective optimizes the final textual response but provides little explicit supervision for learning finding-centered visual representations. 
As a result, models may produce diagnostically correct responses that are only weakly grounded in lesion-specific visual evidence, limiting their ability to accurately localize abnormalities, justify their predictions, and generalize to subtle or atypical lesions. 
This limitation is particularly important in panoramic radiographs, where more than 90\% of apical-periodontitis lesions occupy less than 0.5\% of the image area~\cite{fang2025periodet}. Such subtle findings may be overlooked or confused with normal and treatment-related structures, while non-uniform tooth--pathology distributions may provide shortcuts for plausible predictions without reliable lesion recognition~\cite{hong2025visualization}.

To address this limitation, we introduce \textbf{FineDent}, a curriculum-based framework that progressively organizes dental MLLM training into domain-knowledge initialization, joint understanding--generation learning, and diagnostic reinforcement learning. 
The joint learning stage combines real-image multimodal understanding with finding-conditioned generation, which models pathology-specific radiographic appearances across global and local image scales, including lesion-specific changes under preserved patient anatomy. Diagnostic readback further uses the generated images to supervise the native understanding pathway.
The subsequent reinforcement-learning curriculum progressively extends this capability from localized finding recognition to full-image grounding and open-ended diagnosis.

\begin{figure*}[thbp]
    \centering
    \includegraphics[width=0.85\textwidth]{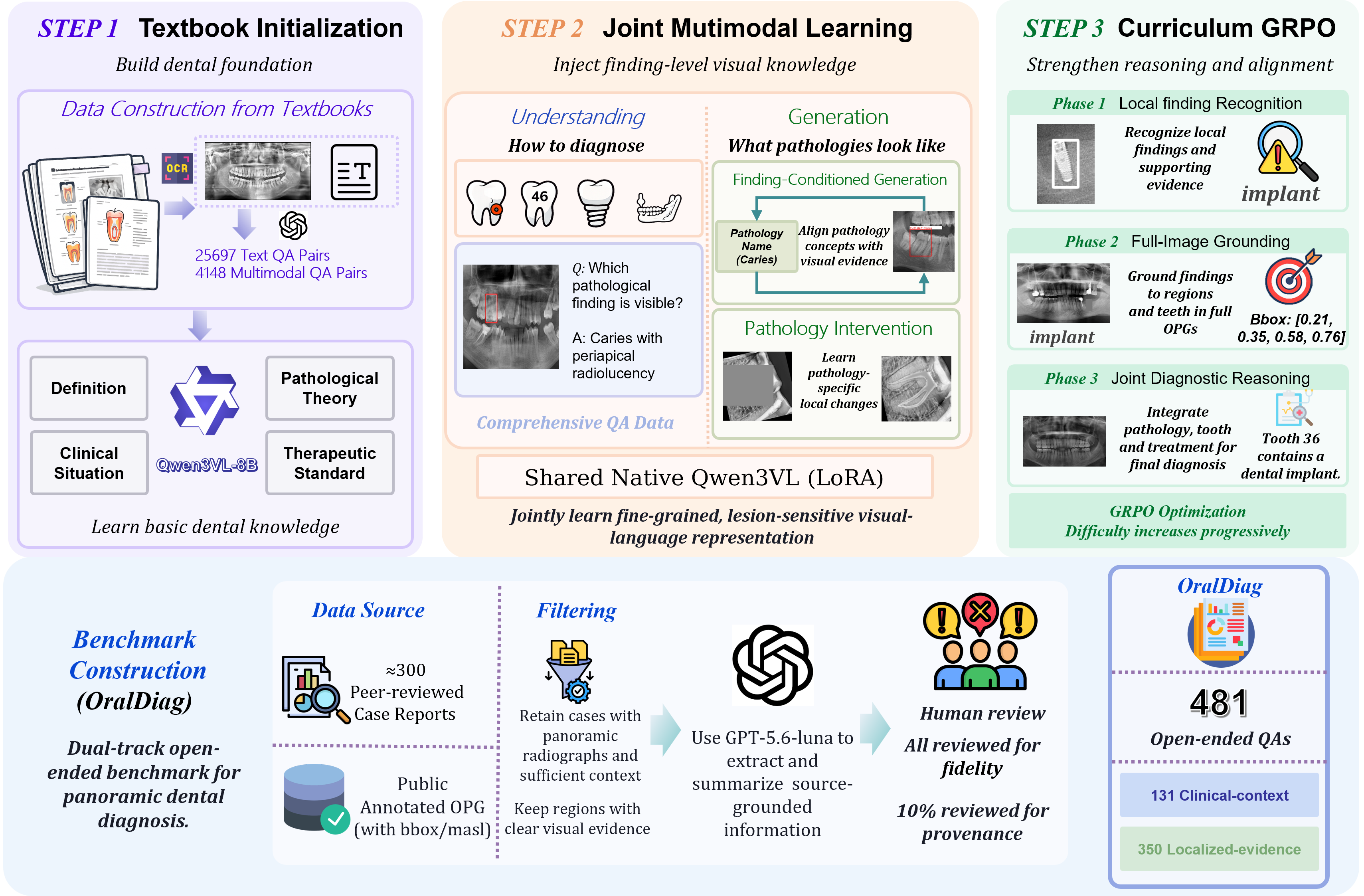}
    \caption{Overview of FineDent and OralDiag. FineDent combines dental knowledge initialization, joint understanding--generation learning, and curriculum GRPO. OralDiag contains 481 verified open-ended questions from case reports and annotated OPGs across clinical-context and localized-evidence tracks.}
    \label{fig:main}
    \vspace{-4mm}
\end{figure*}

Besides, existing dental benchmarks are not well suited to evaluating the capabilities targeted by FineDent. Most score final responses to questions over complete radiographs, making it difficult to determine whether a correct prediction is grounded in the relevant local finding and its visible radiographic characteristics. They also largely omit patient-level context, although age, chief complaints, symptom progression, dental history, and examination findings are often necessary to distinguish conditions with overlapping radiographic appearances and to inform diagnosis, severity assessment, and management \cite{kim2021fundamentals}. Consequently, evaluation emphasizes image-centered answer accuracy while insufficiently assessing evidence-grounded local interpretation and case-level clinical--radiographic reasoning.
To address this gap, we introduce \textbf{OralDiag}, a dual-track open-ended benchmark comprising 481 questions from 406 unique panoramic-radiograph groups. The localized-evidence track pairs a complete radiograph with an unannotated crop and requires both finding identification and justification based on visible radiographic evidence. The clinical-context track requires models to integrate diagnosis-masked patient information with the complete radiograph for case-level diagnostic reasoning.


FineDent achieves an Overall score of \textbf{57.40} on MMOral-OPG, outperforming the strongest competing method by \textbf{12.05} points. On OralDiag, it scores \textbf{45.95} Overall and \textbf{54.31} on the localized-evidence track, ranking first among the evaluated open-weight models on both metrics. Ablation studies further show that the complete joint understanding--generation SFT achieves a cross-benchmark average of \textbf{39.01}, outperforming generative supervision without diagnostic readback (\textbf{38.28}), direct localized-recognition supervision (\textbf{37.32}), and answer-level instruction tuning (\textbf{34.17}).

Our contributions are threefold:
\begin{itemize}
    \item We propose \textbf{FineDent}, a curriculum-based framework that learns fine-grained, finding-centric dental visual representations through domain-knowledge initialization, joint understanding--generation SFT, and progressive diagnostic reinforcement learning.

    \item We introduce \textbf{OralDiag}, a new dual-track benchmark with 481 open-ended questions from 406 OPG groups, designed to evaluate localized visual-evidence interpretation and patient-level clinical-radiographic reasoning.
    
    \item Extensive experiments establish state-of-the-art performance on MMOral-OPG and leading open-weight results on OralDiag. Controlled ablations further validate the proposed joint understanding--generation SFT, showing consistent improvements over answer-level QA and direct localized-recognition supervision.
\end{itemize}
\section{Related Work}
\label{sec:related_work}

\noindent\textbf{MLLMs for Dental Diagnosis.}
Medical MLLMs, including Med-Flamingo~\cite{moor2023med}, LLaVA-Med~\cite{li2023llava}, and Med-PaLM M~\cite{tu2024towards}, have advanced medical image understanding and clinical reasoning via large-scale image–text learning. In dentistry, OralGPT-Omni~\cite{hao2026oralgpt} broadens the supported imaging modalities and clinical tasks, while OralGPT-Plus~\cite{fan2026oralgpt} strengthens panoramic-radiograph reasoning through visual tools, iterative inspection, and diagnostic verification. These advances improve task coverage and diagnostic reasoning, but do not directly address how response-level supervision shapes the learning of finding-specific radiographic representations. FineDent targets this problem through joint understanding–generation SFT, explicitly associating dental findings with their radiographic appearances.

\noindent\textbf{Generation-Enhanced Multimodal Understanding.}
Existing work connects visual understanding and generation along two primary directions. The first develops unified multimodal architectures, such as Unified-IO~\cite{lu2022unified,lu2024unified}, Chameleon~\cite{team2024chameleon}, and NExT-GPT~\cite{wu2023next}, that support both capabilities within a shared framework. The second uses generative objectives as auxiliary supervision for representation learning. ROSS~\cite{wang2025reconstructive} reconstructs visual content from language-model representations, whereas DIVA~\cite{wang2025diffusion} employs diffusion feedback to improve visual encoders.

Related ideas have also been explored in medical imaging. MedM2G~\cite{zhan2024medm2g} and UniMedVL~\cite{ning2025unimedvl} unify medical image understanding and generation, while MedUnifier~\cite{zhang2025medunifier} uses text-grounded generation to improve downstream understanding. However, these methods mainly rely on general image generation, generic text conditioning, or image-level alignment, without explicitly modeling finding-specific radiographic appearances or pathology changes under preserved patient anatomy. FineDent addresses this gap through joint understanding--generation SFT, coupling real-image understanding with finding-conditioned generation across panoramic and localized views. Same-anatomy pathology intervention isolates pathology-specific changes, while diagnostic readback transfers this knowledge to the understanding pathway.

\noindent\textbf{Dental Vision-Language Benchmarks.}
Existing dental benchmarks have progressively broadened MLLM evaluation from panoramic-radiograph QA to diverse imaging modalities, open-ended responses, and region-level annotations. MMOral-Bench~\cite{hao2026towards} focuses on panoramic-radiograph understanding, MMOral-Uni~\cite{hao2026oralgpt} covers broader dental imaging modalities and clinical tasks, and MMOral-X~\cite{fan2026oralgpt} further introduces open-ended questions and regional annotations. However, regional annotations alone do not assess whether a model can interpret and articulate the visible evidence within a specified region. Existing benchmarks also rarely evaluate patient-level clinical context, although patient history, symptoms, and examination findings are often essential for distinguishing conditions with overlapping radiographic appearances and reaching an appropriate diagnosis. OralDiag complements these benchmarks with two open-ended tracks: a localized-evidence track evaluating finding recognition and radiographic-evidence justification, and a clinical-context track evaluating the integration of patient information and panoramic radiographs for case-level diagnosis. Together, they extend dental MLLM evaluation from answer correctness to evidence-grounded local interpretation and patient-level clinical--radiographic reasoning.
\section{FineDent}
\label{sec:method}

As illustrated in Fig.~\ref{fig:main}, we introduce \textbf{FineDent}, a three-stage curriculum framework for fine-grained OPG understanding and diagnosis, comprising textbook-based domain-knowledge learning, joint understanding--generation supervised fine-tuning, and GRPO-based reasoning refinement.



\subsection{Dental Knowledge Learning}


General-purpose MLLMs often lack the systematic dental knowledge required for reliable clinical interpretation~\cite{hao2026towards,fan2026oralgpt}. We therefore adapt Qwen3-VL using source-grounded content from 9 dental textbooks covering oral medicine, oral and maxillofacial surgery and imaging, pediatric dentistry, cariology, periodontology, and endodontics. GPT-4o~\cite{achiam2023gpt} reformulates the extracted text, illustrations, and captions into question--answer pairs, yielding 25,697 text-only and 4,148 multimodal samples. Among 300 randomly sampled pairs manually checked against the original sources, 288 were factually consistent, corresponding to a verification rate of 96.0\%. The resulting dental-knowledge checkpoint initializes the subsequent joint understanding--generation stage.

\begin{figure*}[thbp]
    \centering
    \includegraphics[width=0.95\textwidth]{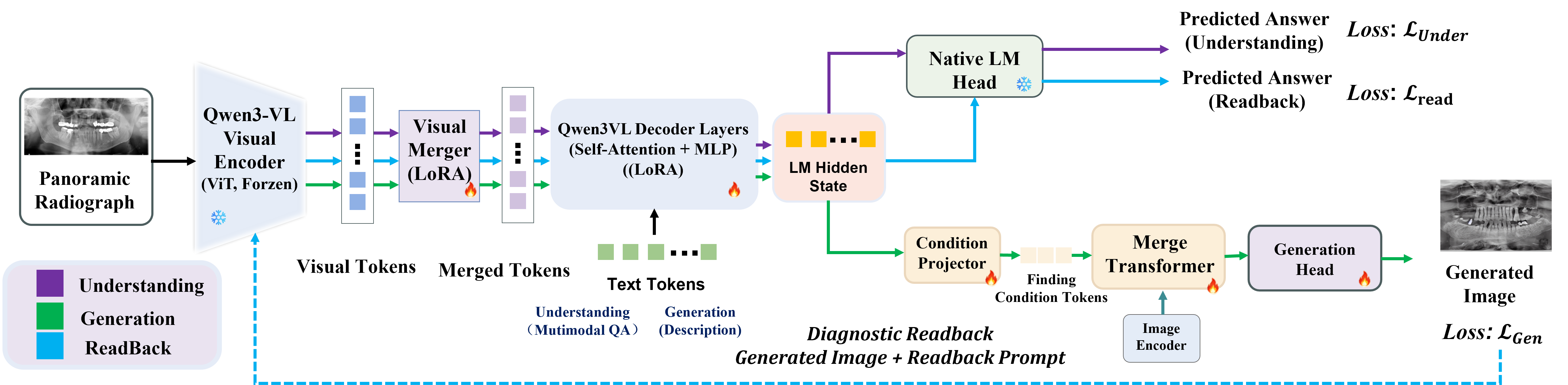}
    \caption{
Overview of the joint understanding--generation framework. Finding-conditioned generation complements multimodal diagnosis through a shared Qwen3-VL backbone, optimized with $\mathcal{L}_{\mathrm{Under}}$, $\mathcal{L}_{\mathrm{gen}}$, and $\mathcal{L}_{\mathrm{read}}$.
}
    \label{fig:arc}
    \vspace{-4mm}
\end{figure*}

\subsection{Joint Understanding--Generation Learning}

FineDent jointly learns diagnostic understanding and finding-conditioned generation to associate dental findings with their radiographic manifestations across global and local image scales.

\noindent\textbf{Dataset Curation.}
We construct understanding and generation training collections from public dental datasets. For understanding, GPT-4o~\cite{achiam2023gpt} converts structured annotations into natural-language question--answer pairs while preserving diagnostic labels and spatial relations, yielding 136,476 samples covering diagnosis, anatomy, tooth localization, and full-radiograph interpretation. For generation, we curate 17,590 finding-conditioned samples for two complementary tasks. Finding-conditioned image generation uses full panoramic radiographs and localized finding crops as generation targets, together with normal and visually confusable regions as reference negatives, providing supervision at both global and local scales. Pathology intervention uses localized lesion crops with bounding-box or mask annotations to construct lesion-attenuated source and pathological target pairs that preserve patient-specific anatomy.

\noindent\textbf{Joint Understanding--Generation Architecture.}
As illustrated in Fig.~\ref{fig:arc}, FineDent augments the Qwen3-VL understanding pathway with an image-generation branch. For understanding, Qwen3-VL processes a radiograph--question pair through its language-model head. For generation, finding-conditioned generation (FCG) generates a radiograph from finding description, while pathology intervention (PI) reconstructs a pathological target from lesion-attenuated source conditioned on finding. The branch comprises a condition projector, an image encoder, a merge Transformer, and an output head, with the condition projector mapping Qwen3-VL hidden states into finding-condition tokens.

Generation starts from random noise for FCG and from the lesion-attenuated source for PI, with the latter also contributing to the multimodal condition. The image encoder converts the image initialized from this base into image tokens, which are fused with the finding-condition tokens by the merge Transformer. The output head then predicts the rectified-flow velocity for target-image recovery. Targets with smaller pixel dimensions are generated directly in pixel space to avoid losing fine-grained radiographic details through compression, whereas larger targets are compressed by a frozen VAE, generated in latent space for computational efficiency, and reconstructed by its decoder. The condition projector and merge Transformer are shared across tasks and resolutions, while the image encoder and output head are specific to the corresponding pixel or latent representation space. Further details are provided in the Appendix.

\noindent\textbf{Generative Supervision.}
Both generation tasks optimize target-image recovery, diagnostic recognizability, and a task-specific objective. For $\tau\in\{\mathrm{FCG},\mathrm{PI}\}$, where FCG and PI denote finding-conditioned image generation and pathology intervention, respectively, we define
\begin{equation}
\mathcal{L}_{\mathrm{gen}}^{(\tau)}
=
\mathcal{L}_{\mathrm{render}}
+
\mathcal{L}_{\mathrm{recog}}
+
\mathcal{L}_{\tau},
\end{equation}
The rendering objective $\mathcal{L}_{\mathrm{render}}$ supervises rectified-flow velocity prediction from the task-specific base $x_0^{(\tau)}$ to the target image $x_1$, where $x_0^{(\tau)}$ is random noise for FCG and the lesion-attenuated source for PI. It encourages faithful target recovery, anatomical consistency, and fine radiographic details, with its complete formulation provided in the Appendix. Because visual fidelity alone does not ensure diagnostic relevance, we further require the generated image $\hat{x}_1$ to be recognizable as the target finding:
\begin{equation}
\mathcal{L}_{\mathrm{recog}}
=
-\log p_{\operatorname{sg}(\theta_{\mathrm{diag}})}
\left(
y_f \mid \hat{x}_1, q_{\mathrm{recog}}
\right),
\end{equation}
where $y_f$ is the target finding, $q_{\mathrm{recog}}$ is the recognition prompt, and $p_{\operatorname{sg}(\theta_{\mathrm{diag}})}$ denotes its conditional likelihood under the current diagnostic pathway with evaluator-side parameter gradients blocked. Thus, $\mathcal{L}_{\mathrm{recog}}$ updates the generation pathway through $\hat{x}_1$, but not the diagnostic evaluator.

\emph{Finding-conditioned image generation.}
FCG is a text-to-image task that learns the correspondence between dental findings and their possible radiographic manifestations. Each sample pairs a finding description $d$ with a target image $x_1$, and Qwen3-VL encodes $d$ as the semantic condition for generating $\hat{x}_1$ from a random-noise base image. The target $x_1$ is used only for supervision and is not provided as an image condition, allowing FCG to learn finding-related appearances across diverse patient anatomies. Its task-specific objective favors matched over mismatched or null conditions and distinguishes the positive finding image from normal or visually confusable references.

\emph{Pathology intervention.}
PI is a finding-conditioned image-to-image task that learns pathology-specific changes while preserving patient-matched anatomy. Each sample contains a pathological target crop $x_1$, a finding description $d$, a lesion annotation $M$, and a lesion-attenuated source crop $x_s$ that suppresses the annotated pathology while retaining surrounding anatomy. The source crop $x_s$ serves as the base image for generation and is encoded with $d$ by Qwen3-VL to provide the multimodal condition. The generation branch recovers the output $\hat{x}_1$ from the preserved structure. The annotation $M$ is used only for source construction and loss computation, not as an input condition. Its objective promotes pathological recovery inside the annotated region and anatomical preservation outside it.

Complete formulations of the rectified-flow objective, task-specific objectives, reference selection, and source-attenuation procedure are provided in the Appendix.

\noindent\textbf{Generation-Guided Joint Learning.}
FineDent jointly optimizes real-image understanding and the two generation tasks under a shared Qwen3-VL parameterization. The Qwen3-VL parameters remain frozen, while trainable LoRA adapters in the multimodal merger and language model are shared across both pathways. Real radiograph--question--answer samples are optimized through the native understanding pathway with the standard autoregressive objective $\mathcal{L}{\mathrm{under}}$. FCG and PI samples use their generation objectives, collectively denoted by $\mathcal{L}{\mathrm{gen}}$, which update the shared adapters through condition encoding in the generation pathway, together with the generation-specific condition projector, image encoder, merge Transformer, and output head. The task-sampling schedule is provided in the Appendix.

Parameter sharing promotes compatible representations but does not ensure that the native understanding pathway can interpret the appearances learned through generation. We therefore feed images generated by FCG and PI back into the understanding pathway as additional diagnostic samples. Each generated image $\hat{x}_1$ is paired with a readback prompt $q_{\mathrm{read}}$ that asks the model to identify the finding and describe its visible radiographic evidence. The corresponding target response $y_{\mathrm{read}}$ is constructed from the sample-specific finding label and evidence annotation:
\begin{equation}
\mathcal{L}_{\mathrm{read}}
=
-
\sum_k
\log p_{\theta}
\left(
y_{\mathrm{read},k}
\mid
\operatorname{sg}(\hat{x}_1),
q_{\mathrm{read}},
y_{\mathrm{read},<k}
\right),
\end{equation}
where $p_{\theta}$ is the autoregressive distribution of the native understanding pathway, $y_{\mathrm{read},k}$ is the $k$-th target token, and $y_{\mathrm{read},<k}$ denotes the preceding target tokens. The stop-gradient operation $\operatorname{sg}(\hat{x}_1)$ detaches the generated image from the generation graph, so $\mathcal{L}_{\mathrm{read}}$ updates only the shared LoRA adapters through the understanding pathway. This complements $\mathcal{L}_{\mathrm{recog}}$: the latter freezes the diagnostic evaluator and updates the generation pathway, whereas readback freezes the generated image and updates the understanding pathway.

The joint objective is
\begin{equation}
\mathcal{L}_{\mathrm{joint}}
=
\mathcal{L}_{\mathrm{under}}
+
\mathcal{L}_{\mathrm{gen}}
+
\mathcal{L}_{\mathrm{read}},
\end{equation}
where $\mathcal{L}_{\mathrm{under}}$ learns diagnosis from real radiographs, $\mathcal{L}_{\mathrm{gen}}$ models finding-specific radiographic appearances, and $\mathcal{L}_{\mathrm{read}}$ transfers this information to the native understanding pathway. Task-sampling ratios are provided in the Appendix. After joint SFT, all generation-specific modules are discarded, while the frozen Qwen3-VL backbone and trained shared LoRA adapters are retained for curriculum GRPO and downstream inference, requiring no image generation at test time.

\subsection{Curriculum-Based GRPO Reasoning Refinement}

Although readback transfers generation-acquired visual knowledge to the understanding pathway, the model must further apply this knowledge to radiographs with broader visual context and fewer diagnostic cues. We therefore introduce a three-stage GRPO curriculum that consolidates the learned finding--appearance representations into localized recognition, full-image grounding, and open-ended diagnosis. 

The GRPO curriculum comprises three stages of increasing diagnostic complexity. Stage~1 focuses on localized finding recognition, requiring the model to identify the finding and its supporting visual evidence from an isolated crop. Stage~2 extends this capability to full-image grounding by conditioning on a queried pathology and requiring the model to localize it to the appropriate tooth or anatomical structure within the panoramic radiograph. Stage~3 removes the pathology cue and transitions to open-ended diagnosis, where the model must jointly detect, localize, and identify abnormalities from the complete image.
The stages are optimized sequentially, each initialized from the preceding checkpoint. Their rewards emphasize finding correctness and visible evidence in Stage~1, accurate and complete pathology grounding in Stage~2, and diagnostic coverage, anatomical grounding, and avoidance of unsupported findings in Stage~3. Further details are provided in the Appendix.

\begin{table*}[t]
\centering
\caption{
Results on MMOral-OPG open-ended VQA and OralDiag.
Dark and light red cells indicate the best and second-best available results in each column, respectively.
}
\label{tab:main_results}

\footnotesize
\setlength{\tabcolsep}{1.55pt}
\renewcommand{\arraystretch}{0.97}

\begin{tabular}{
@{}
l
*{7}{c}
@{\hspace{4pt}}
*{5}{c}
@{}
}
\toprule
\textbf{Model}
& \multicolumn{7}{c}{\textbf{MMOral-OPG}}
& \multicolumn{5}{c}{\textbf{OralDiag}} \\
\cmidrule(lr){2-8}
\cmidrule(lr){9-13}
& \textbf{Teeth}
& \textbf{Patho}
& \textbf{Hist.}
& \textbf{Jaw}
& \textbf{Summ.}
& \textbf{Report}
& \textbf{Overall}
& \textbf{Clinical}
& \textbf{Dental}
& \textbf{Context}
& \textbf{Local}
& \textbf{Overall} \\
\midrule

\rowcolor{propband}
\multicolumn{13}{c}{\rule{0pt}{1.65ex}\textit{Proprietary MLLMs (API)}} \\[-0.5pt]

GPT-4o~\cite{achiam2023gpt}
& 31.48
& 26.05
& 37.56
& 57.42
& 30.37
& 42.50
& 37.50
& \second{44.62}
& \best{51.77}
& \best{26.79}
& \best{57.06}
& \best{48.81} \\

GPT-5
& 39.84
& 29.42
& 44.08
& \best{77.38}
& \second{40.06}
& 28.16
& 42.34
& 39.90
& \second{50.92}
& 25.27
& 54.26
& \second{46.36} \\

\addlinespace[1.2pt]

\rowcolor{opensourceband}
\multicolumn{13}{c}{\rule{0pt}{1.65ex}\textit{Open-Weight MLLMs}} \\[-0.5pt]

InternVL3-38B~\cite{wang2025internvl3_5}
& 33.69
& 22.41
& 29.70
& 46.11
& 20.23
& \second{42.90}
& 34.15
& 34.42
& 41.60
& 20.84
& 45.29
& 38.63 \\

InternVL3-14B~\cite{wang2025internvl3_5}
& 26.22
& 17.59
& 27.16
& 44.06
& 22.91
& 36.40
& 29.27
& 31.46
& 34.01
& 21.37
& 37.29
& 32.95 \\

InternVL3-8B~\cite{wang2025internvl3_5}
& 27.89
& 14.47
& 25.09
& 37.29
& 18.14
& 23.80
& 25.82
& 14.87
& 24.40
& 12.29
& 23.51
& 20.46 \\

Qwen2.5-VL-32B~\cite{Qwen2VL}
& 16.97
& 10.92
& 11.60
& 23.82
& 9.53
& 13.50
& 15.40
& 33.67
& 40.99
& 15.95
& 46.20
& 37.96 \\

Qwen2.5-VL-7B~\cite{Qwen2VL}
& 17.01
& 16.10
& 11.18
& 29.41
& 9.07
& 8.20
& 15.92
& 26.58
& 29.26
& 14.66
& 33.20
& 28.15 \\

Qwen2.5-VL-3B~\cite{Qwen2VL}
& 32.01
& 20.91
& 27.55
& 54.50
& 30.12
& 5.70
& 28.79
& 18.19
& 30.35
& 10.99
& 30.69
& 25.32 \\

LLaVA-OneVision-7B~\cite{li2024llava}
& 28.79
& 13.64
& 30.12
& 55.12
& 20.36
& 23.20
& 29.43
& 27.79
& 21.99
& \second{25.73}
& 23.89
& 24.39 \\

\addlinespace[1.2pt]

\rowcolor{medicalband}
\multicolumn{13}{c}{\rule{0pt}{1.65ex}\textit{Medical-Specific MLLMs}} \\[-0.5pt]

HealthGPT-Pro-32B~\cite{lin2025healthgpt}
& 30.64
& 25.83
& 27.98
& 51.12
& 17.02
& 8.00
& 27.80
& \best{45.28}
& 44.47
& 23.74
& 52.69
& 44.80 \\

HealthGPT-XL32~\cite{lin2025healthgpt}
& 29.80
& 22.16
& 24.11
& 47.82
& 24.77
& 10.00
& 27.17
& 30.10
& 40.67
& 17.48
& 43.34
& 36.30 \\

HuatuoGPT-V-34B~\cite{zhang2023huatuogpt}
& 35.18
& 24.92
& 36.32
& 65.69
& 25.48
& 24.80
& 36.02
& 39.95
& 41.31
& 24.12
& 46.97
& 40.75 \\

MedVLM-R1~\cite{pan2025medvlm}
& 22.42
& 13.71
& 24.42
& 43.88
& 13.57
& 25.80
& 24.70
& 24.47
& 29.72
& 21.76
& 29.71
& 27.55 \\

LLaVA-Med-7B~\cite{li2023llava}
& 0.92
& 1.52
& 0.00
& 0.00
& 0.00
& 24.50
& 4.76
& 17.59
& 15.99
& 15.42
& 17.11
& 16.65 \\

OralGPT-Omni~\cite{hao2026oralgpt}
& 37.26
& \second{43.94}
& \second{55.34}
& 70.50
& 38.57
& 37.90
& 45.31
& --
& --
& --
& --
& -- \\

OralGPT-Plus-7B~\cite{fan2026oralgpt}
& \second{45.34}
& 33.56
& 45.58
& \second{75.38}
& 34.64
& 32.70
& \second{45.35}
& --
& --
& --
& --
& -- \\

\addlinespace[1.2pt]

\rowcolor{agentband}
\multicolumn{13}{c}{\rule{0pt}{1.65ex}\textit{Agentic MLLMs}} \\[-0.5pt]

Mini-o3-7B~\cite{lai2025mini}
& 8.72
& 1.97
& 15.15
& 46.62
& 13.93
& 9.80
& 14.72
& 33.27
& 28.16
& 16.64
& 35.37
& 30.27 \\

\addlinespace[1.2pt]

\rowcolor{oursband}
\multicolumn{13}{c}{\rule{0pt}{1.65ex}\textit{Our Models}} \\[-0.5pt]

\rowcolor{oursrow}
Qwen3-VL-8B-Instruct~\cite{qwen3technicalreport}
& 26.34
& 26.89
& 29.39
& 55.31
& 23.93
& 12.90
& 27.98
& 26.48
& 42.52
& 16.72
& 43.06
& 35.88 \\

\rowcolor{oursrow}
\textbf{FineDent}
& \best{60.49}
& \best{55.42}
& \best{64.82}
& 67.26
& \best{52.38}
& \best{44.10}
& \best{57.40}
& 42.51
& 48.37
& 23.59
& \second{54.31}
& 45.95 \\

\bottomrule
\end{tabular}
\end{table*}

\section{OralDiag benchmark}


\noindent\textbf{Data Curation.}
OralDiag is a dual-track open-ended benchmark covering clinical-context and localized-evidence evaluation. For the clinical-context, we screened approximately 300 peer-reviewed dental case reports and retained cases containing panoramic radiographs, sufficient patient context, and answerable questions. GPT-5.6 reorganized the source-grounded patient information after removing diagnoses, radiographic descriptions, treatment plans, and other answer-revealing content. Each item comprises an OPG, patient context, an open-ended question, a reference answer, and supporting clinical evidence. For the localized-evidence track, we curated region-annotated public OPGs, excluded visually ambiguous regions, and paired each full radiograph with an unmarked local crop. Verified labels and evidence annotations were converted into a question, a canonical finding, and supporting evidence, while the region annotations were retained only for construction and auditing. All items were manually reviewed, with 10\% additionally cross-checked against the original sources, and all benchmark OPG groups were excluded from training at the image-group level.

\noindent\textbf{Data Statistics.}
OralDiag contains 481 items from 406 unique OPG groups: 131 clinical-context questions from 74 cases and 350 localized-evidence questions from 332 groups. By diagnostic content, 199 \textit{Clinical} items assess pathology and clinical reasoning, while 282 \textit{Dental} items assess dentition and treatment status. The clinical-context track covers diagnosis and differential diagnosis (39), severity and risk (14), treatment planning (28), and dental or restorative status (50). The localized-evidence track covers local lesions (118), treatment status (116), and dentition or eruption status (116), with six near-balanced labels of 58--59 items each.

\noindent\textbf{Evaluation Settings.}
Following established open-ended evaluation protocols for dental MLLMs~\cite{hao2026towards,fan2026oralgpt}, we use a fixed GPT-5-mini judge with task-specific zero-shot rubrics. Given the question, source-grounded reference answer and evidence, and model response,it assigns a score between 0 and 1 based on diagnostic correctness, localization, completeness, evidence consistency, and unsupported claims. We report two complementary evaluation views. \textit{Clinical} and \textit{Dental} partition questions by diagnostic content, covering pathology-related diagnosis, and dentition or treatment status, respectively. \textit{Context} and \textit{Local} instead correspond to the two OralDiag tracks, measuring patient-level clinical--reasoning and localized finding recognition with evidence interpretation. All models are evaluated using identical inputs, prompts, response-length constraints, judge configurations, and scoring criteria.

\section{Experiments}
\label{sec:experiments}

\subsection{Experimental Setup}

\paragraph{Experimental Settings.}
All experiments are conducted on 8 NVIDIA H100 GPUs using
Qwen3-VL-8B-Instruct~\cite{qwen3technicalreport} as the backbone. We use a global batch size of 32 and a learning rate of $5\times10^{-5}$. LoRA is configured with rank 16, scaling factor 32, and dropout 0.05, and is applied to the language model and multimodal merger using the same target modules as in SFT.
The visual encoder and the original backbone parameters remain frozen throughout training.

\paragraph{Benchmark Settings.}
We evaluate FineDent on two open-ended benchmarks. MMOral-OPG~\cite{hao2026towards} contains 578 QA pairs over 100 panoramic radiographs, covering Teeth, Pathology, History, Jaw, Summary, and Report; Overall averages all questions. OralDiag contains 481 questions from 406 OPG groups and is reported along two orthogonal axes. Context and Local evaluate its clinical-context and localized-evidence tracks, whereas Clinical and Dental regroup the questions by diagnostic content, distinguishing pathology-related reasoning from dentition and treatment-status assessment. Overall averages all 481 questions.


\newcommand{\cmark}{\textcolor{blue!70!black}{\ding{51}}}
\newcommand{\xmark}{\textcolor{gray!55}{\ding{55}}}

\begin{table}[t]
\centering
\caption{
Effect of the progressive training pipeline. \textbf{Text.}, \textbf{Under.}, and \textbf{Gen.} denote textbook initialization, multimodal understanding supervision, and localized generative supervision, respectively; \textbf{G1--G3} denote the three phase curriculum GRPO. Rows cumulatively add components, and the shaded row is FineDent. Best and second-best results are shown in \textbf{bold} and \underline{underlined}.
}
\label{tab:progressive_training}

\small
\renewcommand{\arraystretch}{1.08}
\setlength{\tabcolsep}{0pt}

\begin{tabular*}{\columnwidth}{
@{\extracolsep{\fill}}
cccccc
@{\hspace{4pt}}
cc
@{\hspace{4pt}}
cc
@{}
}
\toprule

\multicolumn{6}{c}{\textbf{Training Components}}
& \multicolumn{2}{c}{\textbf{MMOral-OPG}}
& \multicolumn{2}{c}{\textbf{OralDiag}} \\

\cmidrule(lr){1-6}
\cmidrule(lr){7-8}
\cmidrule(lr){9-10}

\textbf{Text.}
& \textbf{Under.}
& \textbf{Gen.}
& \textbf{G1}
& \textbf{G2}
& \textbf{G3}
& \textbf{Path.}
& \textbf{Overall}
& \textbf{Local}
& \textbf{Overall} \\

\midrule

\xmark & \xmark & \xmark & \xmark & \xmark & \xmark
& 26.89
& 27.98
& 43.06
& 35.88 \\

\cmark & \xmark & \xmark & \xmark & \xmark & \xmark
& 28.41
& 31.64
& 43.69
& 37.59 \\

\cmark & \cmark & \xmark & \xmark & \xmark & \xmark
& 43.36
& 48.24
& 39.49
& 34.62 \\

\cmark & \cmark & \cmark & \xmark & \xmark & \xmark
& 50.75
& 56.11
& 49.03
& 39.98 \\

\midrule

\cmark & \cmark & \cmark & \cmark & \xmark & \xmark
& \textbf{55.98}
& \underline{56.63}
& 51.46
& \textbf{47.67} \\

\cmark & \cmark & \cmark & \cmark & \cmark & \xmark
& 55.14
& 55.55
& \underline{54.20}
& \underline{46.99} \\

\rowcolor{blue!6}
\cmark & \cmark & \cmark & \cmark & \cmark & \cmark
& \underline{55.42}
& \textbf{57.40}
& \textbf{54.31}
& 45.95 \\

\bottomrule
\end{tabular*}
\end{table}

\subsection{Main Results}

Table~\ref{tab:main_results} compares FineDent with representative proprietary, general-purpose open-weight, medical-specific, and agentic MLLMs. On MMOral-OPG, FineDent achieves the best Overall score of 57.40, outperforming the strongest baseline by 12.05 points and ranking first in five of the six dimensions. On OralDiag, FineDent obtains an Overall score of 45.95, ranking third among all evaluated models and first among evaluated open-weight models. It further achieves a Local score of 54.31, ranking second overall and first among evaluated open-weight models. Compared with the Qwen3-VL-8B-Instruct backbone, FineDent improves MMOral-OPG Overall by 29.42 points, OralDiag Overall by 10.07 points, and Local by 11.25 points. These results demonstrate strong improvements in both broad panoramic-radiograph understanding and fine-grained visual-evidence interpretation.

OralDiag also indicates a performance gap between localized evidence interpretation and patient-level clinical reasoning. Across the evaluated models, the best Local score reaches 57.06, whereas the best Context score is only 26.79. FineDent shows the same disparity, achieving 54.31 on Local but 23.59 on Context. Across most models, Dental scores also exceed Clinical scores, suggesting that models handle dentition and treatment-status questions more reliably than pathology-related, case-specific judgments.


\begin{table*}[t]
\centering
\caption{
Controlled 500-step ablation from the same textbook-initialized checkpoint. Under., LRec, FCG, PI, and Read denote multimodal understanding, localized recognition, finding-conditioned generation, pathology intervention, and diagnostic readback. LRec uses the same localized samples as FCG/PI. Average is the mean of the two Overall scores; best and second-best distinct results are bold and underlined.
}
\label{tab:controlled_ablation}

\scriptsize
\setlength{\tabcolsep}{2.15pt}
\renewcommand{\arraystretch}{1.08}

\resizebox{\textwidth}{!}{
\begin{tabular}{ccccc|ccccccc|ccccc|c}
\toprule
\multicolumn{5}{c|}{Additional Training Components}
& \multicolumn{7}{c|}{MMOral-OPG}
& \multicolumn{5}{c|}{OralDiag}
& Average \\
\cmidrule(lr){1-5}
\cmidrule(lr){6-12}
\cmidrule(lr){13-17}

Under. & LRec & FCG & PI & Read
& Teeth & Path. & Hist. & Jaw & Summ. & Report & Overall
& Clinical & Dental & Context & Local & Overall
& \\
\midrule

\xmark & \xmark & \xmark & \xmark & \xmark
& 32.90 & 28.41 & 33.50 & 45.75
& 26.19 & 25.20 & 31.64
& 35.13 & \underline{39.33} & 21.30
& 43.69 & \underline{37.59}
& 34.62 \\

\cmark & \xmark & \xmark & \xmark & \xmark
& 37.72 & 32.15 & 45.18 & 53.77
& 29.21 & 30.30 & 38.30
& 32.06 & 28.62 & 21.22
& 33.34 & 30.04
& 34.17 \\

\cmark & \cmark & \xmark & \xmark & \xmark
& 39.06 & \underline{36.07} & 46.35 & 50.94
& 30.63 & \textbf{31.90} & 38.79
& \underline{35.68} & 35.96 & \textbf{21.98}
& 41.03 & 35.84
& 37.32 \\

\cmark & \xmark & \cmark & \xmark & \xmark
& 38.37 & 34.77 & \textbf{48.18} & 49.43
& 29.52 & 28.50 & 37.85
& 31.81 & 33.40 & 21.15
& 37.09 & 32.74
& 35.30 \\


\cmark & \xmark & \xmark & \cmark & \xmark
& \underline{39.19} & 33.83 & 45.11
& \underline{56.13} & 33.17 & \underline{30.80}
& \textbf{39.41}
& \textbf{35.93} & 34.15 & 21.22
& 40.00 & 34.89
& 37.15 \\


\midrule

\cmark & \xmark & \cmark & \cmark & \xmark
& \textbf{39.83} & \textbf{36.44} & \underline{48.11}
& 51.87 & \underline{33.34} & 29.01
& 38.97
& 35.64 & 38.98 & 21.17
& \underline{43.74} & \underline{37.59}
& \underline{38.28} \\

\rowcolor{gray!15}
\cmark & \xmark & \cmark & \cmark & \cmark
& 37.57 & 35.05 & 46.83
& \textbf{56.73} & \textbf{35.25} & 30.73
& \underline{39.32}
& 35.62 & \textbf{40.86} & \underline{21.92}
& \textbf{44.96} & \textbf{38.69}
& \textbf{39.01} \\

\bottomrule
\end{tabular}
}
\end{table*}

\subsection{Ablation Studies}

\noindent\textbf{Capability Evolution across Training Stages.}
Table~\ref{tab:progressive_training} shows the effect of successive training stages. Textbook initialization improves MMOral-OPG and OralDiag Overall from 27.98/35.88 to 31.64/37.59. Understanding supervision then raises MMOral-OPG Overall and Pathology to 48.24 and 43.36, but reduces Local and OralDiag Overall to 39.49 and 34.62, suggesting improved answer-level prediction without correspondingly reliable lesion-specific recognition, potentially through global context or dataset priors.

Joint understanding--generation learning mitigates this limitation, improving MMOral-OPG Overall, Pathology, Local, and OralDiag Overall to 56.11, 50.75, 49.03, and 39.98. The GRPO curriculum progressively expands capability from localized recognition to full-image grounding and cue-free diagnosis. G1 raises Pathology, Local, and OralDiag Overall to 55.98, 51.46, and 47.67; G2 further increases Local to 54.20; and G3 achieves the best MMOral-OPG Overall of 57.40 while maintaining Local at 54.31.

\begin{figure}[t]
    \centering
    \includegraphics[width=0.5\textwidth]{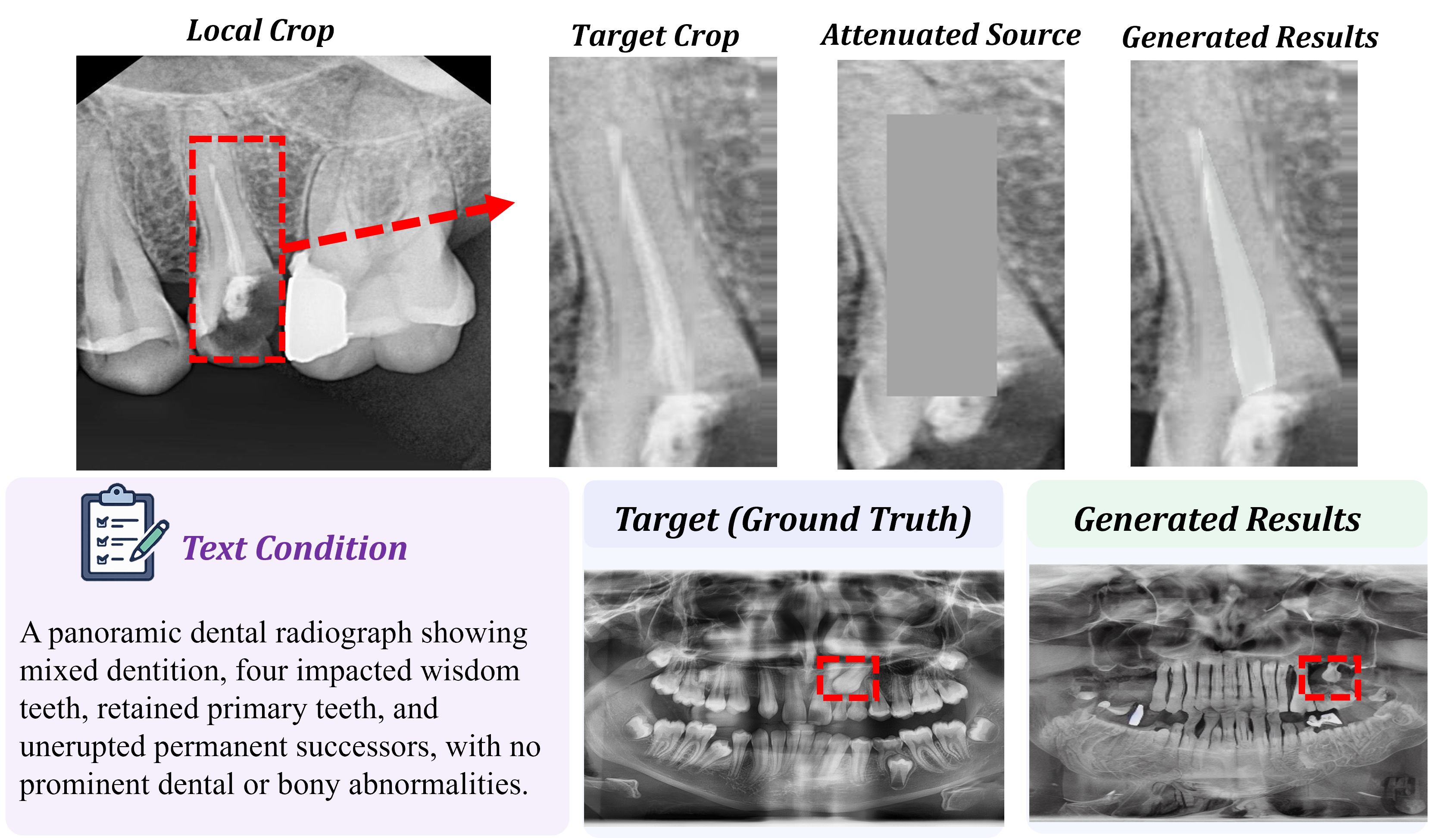}
    \caption{
    Qualitative generation results. Top: pathology intervention reconstructs a dental implant from the attenuated source while preserving the surrounding anatomy. Bottom: finding-conditioned generation produces a panoramic radiograph showing mixed dentition, four impacted wisdom teeth, retained primary teeth, and unerupted permanent successors, without prominent dental or bony abnormalities.
    }
    \label{fig:generated}
\end{figure}

\noindent\textbf{Controlled Analysis of Generative Supervision.}
For efficient comparison, Table~\ref{tab:controlled_ablation} trains each variant for 500 additional steps from the same textbook-initialized checkpoint, compared with 3,328 steps for the full joint SFT. Consistent with the progressive ablation, Under. improves MMOral-OPG Overall from 31.64 to 38.30 but reduces Local from 43.69 to 33.34, indicating stronger answer prediction without reliable association between findings and their localized evidence. Using the same localized samples and annotations, LRec recovers Local to 41.03 and raises Average to 37.32, confirming the benefit of explicitly linking findings to local radiographic evidence. Among the individual generation objectives, PI achieves a higher Average than FCG (37.15 vs.\ 35.30). Combining FCG and PI further reaches 43.74 on Local, 37.59 on OralDiag Overall, and 38.28 on Average, exceeding LRec by 2.71, 1.75, and 0.96 points, respectively. These results show that the complementary generative objectives provide benefits beyond direct localized recognition.

With both generative objectives fixed, diagnostic readback improves MMOral-OPG Overall from 38.97 to 39.32, OralDiag Overall from 37.59 to 38.69, Local from 43.74 to 44.96, and Average from 38.28 to 39.01. This improvement supports its role in transferring generation-acquired visual information to the native understanding pathway. Figure~\ref{fig:generated} provides examples of the generation tasks: PI introduces localized changes within the attenuated region while preserving surrounding anatomy, whereas FCG produces a panoramic image reflecting condition-relevant dental characteristics rather than reconstructing the target-specific anatomy.

\section{Conclusion}

We presented FineDent, a curriculum-based framework that combines dental knowledge initialization, joint understanding--generation learning, and progressive diagnostic reinforcement learning for panoramic radiograph analysis. Through finding-conditioned generation and diagnostic readback, FineDent strengthens associations between dental findings and their radiographic manifestations while retaining the native understanding pathway for inference. We also introduced OralDiag, a dual-track benchmark for localized visual-evidence interpretation and patient-level clinical--radiographic reasoning. Experiments and controlled analyses show consistent gains in pathology recognition, panoramic-radiograph understanding, and localized evidence interpretation, while the persistent gap in clinical-context reasoning highlights the need for better integration of subtle radiographic findings with patient-specific information.

\appendix
\setcounter{secnumdepth}{2}

\section{Training Data Construction}
\label{app:data}

\subsection{Dental Knowledge Dataset}
\label{app:dental_knowledge_data}

The dental-knowledge collection is constructed from nine authoritative dental textbooks covering major clinical domains, including oral medicine, oral and maxillofacial surgery, oral and maxillofacial radiology, pediatric dentistry, cariology, periodontology, endodontics, and preventive dentistry. Table~\ref{tab:dental_knowledge_statistics} summarizes the contribution of each source textbook. The collected materials include textual descriptions, clinical explanations, and visually grounded information from textbook figures, radiographic examples, and illustrations.

\begin{table}[t]
\centering
\caption{
Statistics of the textbook-derived dental knowledge dataset.
The listed textbooks are from the Peking University Dental Textbook Series or Oral Medicine Series.
Text QA and Figure QA denote question--answer pairs generated from textual content and textbook figures, respectively.
}
\label{tab:dental_knowledge_statistics}
\small
\setlength{\tabcolsep}{3pt}
\begin{tabular}{lrr}
\toprule
\textbf{Source textbook} & \textbf{Text} & \textbf{Fig.}\\
\midrule
Oral and Maxillofacial Surgery (Peking Univ.)
& 4,835 & 814\\

Endodontics (Peking Univ.)
& 3,697 & 494\\

Oral and Maxillofacial Radiology (Oral Med.)
& 3,514 & 1,399\\

Oral Medicine (Oral Med.)
& 2,980 & 405\\

Clinical Periodontology, 2nd Ed.
& 2,938 & 228\\

Oral and Maxillofacial Surgery (Oral Med.)
& 2,492 & 409\\

Pediatric Dentistry, 2nd Ed.
& 2,157 & 264\\

Clinical Cariology, 2nd Ed.
& 1,706 & 112\\

Preventive Dentistry, 2nd Ed.
& 1,378 & 23\\

\midrule
Total
& 25,697 & 4,148\\
\bottomrule
\end{tabular}
\end{table}

Before question construction, we first process each textbook page to extract structured source information. We apply OCR to recover page-level text and extract textbook figures, captions, and layout information from the original documents. We preserve the extracted text, figures, captions, and surrounding section context together with their page-level provenance, allowing each generated QA pair to be traced back to its original textbook source. We then use GPT-4o to construct both text-only and figure-grounded QA pairs. For text-only pages, GPT-4o receives the extracted text and source information; for figure-based pages, it additionally receives the corresponding figure image, caption, and contextual text. We constrain GPT-4o to use only the provided textbook evidence and avoid unsupported additions.

\paragraph{Textbook QA construction prompt.}
The following system prompt is shared by the text-only and figure-grounded variants; \texttt{<source type>} is replaced by either \texttt{page} or \texttt{figure}.
\begin{quote}\small
\emph{You are an expert dataset curator for textbook knowledge distillation. Your task is to extract diagnosis-related dental knowledge from a textbook <source type> and convert it into high-quality question--answer pairs. Use only the supplied source content, metadata, caption, and image when available; do not add outside knowledge. Generate only as many pairs as the source genuinely supports, and return an empty list for front matter, publishing metadata, low-information OCR, or content without substantive clinical knowledge. Questions and answers must be self-contained, concise, non-duplicative, clinically faithful, and written in English. Prioritize diseases, symptoms, signs, examination, imaging, pathology, diagnostic criteria, differential diagnosis, classification, treatment indications, contraindications, treatment choice, and prognosis. Exclude communication, consent, law, ethics, policy, administration, and publishing metadata. Do not speculate. Include short source-grounded evidence spans. For a figure input, every pair must materially depend on visible image evidence and must contain an evidence item beginning with ``VISUAL:''. Return valid JSON only, with a \texttt{qa\_pairs} array whose entries contain \texttt{question}, \texttt{answer}, \texttt{category}, \texttt{question\_type}, \texttt{difficulty}, and \texttt{evidence}.}
\end{quote}

For a text-only page, the user prompt is:
\begin{quote}\small
\emph{Generate grounded QA pairs from the following textbook page. Write the final question and answer fully in English. Keep only content directly relevant to dental diagnosis or treatment decision-making. This input is text only: do not generate a question whose answer requires viewing a figure, photograph, or radiograph unless the relevant finding is explicitly described in the supplied text. Do not use a figure number or label alone as evidence. Preserve valid knowledge from case narratives, but rewrite case-specific details into a broader diagnostic or treatment question when supported. Return an empty \texttt{qa\_pairs} list when the page contains no substantive clinical knowledge. Source metadata: <book identifier>, <book title>, <page identifier>, <page number>, and <figure count>. Page text: <extracted page text>.}
\end{quote}

For a textbook figure, GPT-4o receives the image together with the following user prompt:
\begin{quote}\small
\emph{Generate grounded QA pairs from the following textbook figure. Write the final question and answer fully in English. Treat the image as the primary source and the caption and surrounding text as supporting sources. Prefer one to three high-value pairs that genuinely require the image. Tie every pair to visible findings in this specific image, such as lesion location, morphology, surface pattern, symmetry, missing teeth, restorations, or radiographic density. Do not generate generic background questions that could be answered without viewing the image, and do not infer beyond the image, caption, and context. For every retained pair, include at least one English evidence item beginning with ``VISUAL:''. Return an empty \texttt{qa\_pairs} list if reliable visual grounding is unavailable. Source metadata: <book identifier>, <book title>, <figure identifier>, <page identifier>, <page number>, <caption>, <caption position>, and <bounding box>. Context text: <surrounding section text>.}
\end{quote}

Generated samples are further filtered through manual auditing. Specifically, reviewers examine randomly sampled question--answer pairs against the original textbook materials using three criteria: (1) factual consistency with the source content, (2) correctness of the clinical interpretation, and (3) adequacy of visual grounding for multimodal samples. Samples violating these criteria, including unsupported statements, incorrect clinical conclusions, or questions without sufficient evidence from the source material, are removed from the final dataset.

Among 300 randomly sampled generated pairs, 288 satisfy all auditing criteria, while the remaining 12 samples are excluded due to factual inconsistency or insufficient grounding, yielding a 96.0\% acceptance rate after manual verification. The final textbook-derived checkpoint is used as the common initialization for joint SFT and all controlled ablation experiments.

\subsection{Understanding SFT Dataset}
\label{app:understanding_data}

The understanding-SFT collection is constructed from publicly available dental image datasets with structured annotations~\cite{haocharacteristics} The collection contains 136,476 image--question--answer examples covering abnormality recognition, anatomical localization, dentition status assessment, treatment-status identification, and complete-radiograph interpretation. Table~\ref{tab:understanding_statistics} summarizes the contribution of each source dataset.

The collected datasets contain complementary annotation types, including diagnostic labels, bounding boxes, tooth identifiers, and anatomical relations. These structured annotations are converted into natural-language question--answer pairs with GPT-4o while preserving the original clinical semantics and spatial correspondence. The constructed questions cover both direct recognition and evidence-grounded interpretation. For datasets containing regional annotations, the annotated regions are used only during question construction; the model receives the original unmarked radiograph during training without bounding boxes, masks, or coordinate information.

\paragraph{Structured-annotation QA construction prompt.}
For each annotation, GPT-4o receives a provenance-locked packet containing the source dataset, case and annotation identifiers, optional FDI tooth number, normalized labels, annotation box, evidence type, source URL, license, version, split, annotation checksum, and requested number of QA pairs. The system prompt is reproduced below.
\begin{quote}\small
\emph{You create dental-radiograph QA training examples from a structured annotation packet. The packet is the only source of truth. Do not inspect or imagine the image. Do not add morphology, severity, treatment recommendations, disease stage, another tooth, or another finding. Generate exactly the requested number of concise English QA pairs. Always ask for the diagnosis or condition at the annotated tooth or region. Only when an FDI tooth number is supplied, also ask which tooth is associated with the annotated diagnosis. Use only the supplied FDI tooth number and diagnosis labels; never infer a tooth number from a bounding box. Answers must be direct and clinically neutral. Return only the requested JSON object.}
\end{quote}
The corresponding user message is \emph{``Annotation packet: <serialized annotation packet>''}. If an FDI number is unavailable, GPT-4o generates one \texttt{condition\_at\_tooth\_or\_region} pair. If an FDI number is available, it generates that pair plus one \texttt{tooth\_for\_condition} pair. A strict JSON schema fixes the number of returned pairs and the allowable question types. Deterministic post-generation checks reject outputs that introduce a diagnosis, tooth number, severity descriptor, or clinical detail unsupported by the packet.

All samples derived from the same parent radiograph are assigned a shared group identifier before dataset splitting. Different questions, local crops, resized variants, and alternative annotation views originating from the same radiograph remain within the same split; consequently, anatomically identical or overlapping radiographs do not cross the resulting partitions.

\begin{table}[t]
\centering
\caption{
Statistics of datasets used for multimodal understanding SFT.
The datasets are collected from publicly available dental image repositories and benchmarks, including DENTEX~\cite{hamamci2023dentex}, DentIRO, BRAR, and other public dental radiography collections.
}
\label{tab:understanding_statistics}
\small
\setlength{\tabcolsep}{4pt}
\begin{tabular}{lr}
\toprule
\textbf{Dataset} & \textbf{Understanding Samples}\\
\midrule
YOLO 8 Dental & 24,278\\
Dental Dataset v3 & 18,960\\
Dental & 16,285\\
Romanian Panoramic / Zenodo & 15,206\\
DentIRO & 13,522\\
DENTEX & 7,088\\
Dental Radiography & 8,012\\
DentalDetect1 & 6,252\\
Real Dental Dataset & 5,871\\
Tooth & 5,864\\
BRAR & 5,611\\
Dental OPG XRAY & 2,290\\
Dental Implants 2.0 & 2,669\\
OII-DS & 1,524\\
Kennedy Classification OPG & 801\\
Dual-labeled Dataset & 603\\
Tooth Decay & 318\\
Step-1 & 241\\
Children's Dental Panoramic Radiographs & 168\\
Teeth Labeling & 185\\
AAAI Periapical Lesion & 153\\
COde & 138\\
DenPAR & 129\\
Panoramic Dental Dataset & 108\\
Evident Caries & 17\\
Dentistry-VIBIR & 65\\
Dental Periapical X-rays & 72\\
Dental Periapical X-rays-BBox & 46\\
\midrule
\textbf{Total} & \textbf{136,476}\\
\bottomrule
\end{tabular}
\end{table}

\subsection{Generation Dataset}
\label{app:generation_data}

The generation collection is constructed from the same publicly available dental image sources and contains 17,590 finding-conditioned samples, including 12,195 finding-conditioned generation (FCG) samples and 5,395 pathology intervention (PI) samples. The detailed distribution of generation samples is summarized in Table~\ref{tab:generation_statistics}.

For FCG, samples are constructed by pairing source-grounded finding descriptions with corresponding target images. The collection includes both complete panoramic radiographs and localized finding regions, providing supervision at global and localized spatial scales. Each FCG sample contains a finding description, a target image, and optional normal or visually confusable references when available. Negative references are discarded when they may validly coexist with the positive finding or when label hierarchy introduces ambiguity, reducing the possibility that condition ranking learns artificial mutual-exclusion shortcuts.

For PI, samples are constructed from localized patient-matched source--target pairs. Each record contains a pathological target image, lesion annotation, lesion-attenuated source image, finding label, and evidence description. The source image is generated by attenuating the annotated pathological region while preserving surrounding anatomical structures. Source and target images maintain identical geometry, enabling localized pathology recovery while preserving patient-specific anatomical context.

The lesion annotation is used only for source construction, spatial weighting, and auditing. Neither bounding boxes nor masks are provided as model inputs, so the generation pathway receives no explicit localization coordinates.

\begin{table}[t]
\centering
\caption{
Statistics of datasets used for generation supervision.
FCG denotes finding-conditioned generation and PI denotes pathology intervention.
}
\label{tab:generation_statistics}
\small
\setlength{\tabcolsep}{4pt}
\begin{tabular}{lrrr}
\toprule
\textbf{Dataset} & \textbf{FCG} & \textbf{PI} & \textbf{Total}\\
\midrule
YOLO 8 Dental & 2,901 & 0 & 2,901\\
Dental Dataset v3 & 42 & 0 & 42\\
Dental & 1,540 & 0 & 1,540\\
Romanian Panoramic / Zenodo & 1,368 & 0 & 1,368\\
DENTEX & 3,355 & 0 & 3,355\\
Dental Radiography & 1 & 0 & 1\\
DentalDetect1 & 3 & 0 & 3\\
Real Dental Dataset & 62 & 0 & 62\\
Tooth & 28 & 0 & 28\\
Dental OPG XRAY & 1,836 & 0 & 1,836\\
OII-DS & 861 & 0 & 861\\
Kennedy Classification OPG & 105 & 0 & 105\\
Step-1 & 34 & 0 & 34\\

Children's Dental Panoramic Radiographs & 59 & 0 & 59\\
Dentistry-VIBIR & 0 & 1,922 & 1,922\\
Dental Periapical X-rays & 0 & 1,682 & 1,682\\
Dental Periapical X-rays-BBox & 0 & 1,340 & 1,340\\
Evident Caries & 0 & 451 & 451\\
\midrule
\textbf{Total} & \textbf{12,195} & \textbf{5,395} & \textbf{17,590}\\
\bottomrule
\end{tabular}
\end{table}

\subsection{GRPO Dataset Construction}
\label{app:grpo_data}

We construct the GRPO dataset from public dental-radiograph sources with annotations that support localized recognition, image grounding, and diagnostic reasoning. We first group all radiographs by their parent-image identifier and split the data at the image-group level. Samples derived from the same radiograph, including different questions, crops, annotation views, or resized variants, remain within the same partition. Therefore, the GRPO dataset does not share parent radiographs with the joint-SFT datasets.

The resulting GRPO dataset contains 26,000 policy-training examples organized into three curriculum stages with increasing diagnostic complexity. G1 contains 6,000 local-recognition examples constructed from finding crops, normal regions, hard negatives, and tooth-status annotations. These examples require the model to identify the target finding and describe its visible evidence from localized regions. G2 contains 10,000 cross-scale grounding examples that combine complete OPGs with localized evidence. These examples train the model to associate local findings with their corresponding locations in the full radiograph, including finding identification, evidence description, and tooth localization when reliable. G3 contains 10,000 complete-OPG diagnosis examples covering multiple findings, visually confusable alternatives, unsupported-finding rejection, and structured diagnostic report generation. Together, these three stages progressively extend the model capability from local evidence recognition to full-image diagnostic reasoning.

For each GRPO sample, we retain the source dataset, parent-image identifier, canonical finding label, visible morphology or evidence description, reliable FDI identifier when available, localization target when available, and confusable labels for rejection tasks. These annotations are converted into deterministic reward signals during GRPO optimization. Bounding boxes and masks are used only for constructing local crops and computing localization rewards; they are not provided as visual inputs to the policy.

\section{FineDent Training Details}
\label{app:architecture}

\subsection{Overall Training Pipeline}
\label{app:overall_pipeline}

FineDent is trained through three consecutive stages. Dental-knowledge initialization first adapts Qwen3-VL-8B-Instruct~\cite{qwen3technicalreport} to source-grounded textbook question--answer pairs. Joint supervised fine-tuning (SFT) then starts from this checkpoint and jointly learns real-image understanding, finding-conditioned generation (FCG), pathology intervention (PI), and diagnostic readback. After joint SFT, all generation-specific modules are discarded; the retained Qwen3-VL model with trained adapters is further optimized with a three-stage curriculum GRPO procedure for localized recognition, full-image grounding, and open-ended diagnosis. The generation branch therefore serves only as a training-time source of supervision and introduces neither image synthesis nor additional generation parameters at inference time.

During GRPO optimization, only the retained shared LoRA adapters are updated, while the original Qwen3-VL parameters remain frozen.

\subsection{Joint Understanding--Generation Training}
\label{app:joint_architecture}

FineDent augments the native Qwen3-VL understanding pathway with a training-only generation pathway to learn finding-centric radiographic representations. The two pathways share trainable semantic adaptation through the Qwen3-VL backbone but operate on different inputs and task-specific modules. The understanding pathway processes real radiographs with user questions through the native visual encoder, multimodal merger, and language model, producing autoregressive diagnostic responses. In contrast, the generation pathway models the evolution of an image state conditioned on finding-related semantic information extracted by Qwen3-VL.

During joint SFT, the original Qwen3-VL backbone and visual encoder parameters remain frozen. Trainable LoRA adapters are inserted into the multimodal merger and language model and are optimized by real-image understanding, generation conditioning, and diagnostic readback objectives. These shared adapters form the semantic interface between the diagnostic and generation pathways while the pretrained Qwen3-VL parameters remain unchanged. During joint SFT, the shared LoRA adapters receive gradients from \(\mathcal L_{\mathrm{under}}\), generation-conditioning objectives, and \(\mathcal L_{\mathrm{read}}\), whereas \(\mathcal L_{\mathrm{recog}}\) updates the generation pathway by backpropagating through the generated image while blocking gradients to the diagnostic evaluator.

For clarity, we denote a finding description as \(d\), a lesion-attenuated source image as \(x_s\), and an intermediate generation state as \(x_t\). For FCG, only the language component of Qwen3-VL is used to encode the finding description into semantic representations:
\[
h_c=Q_{\mathrm{text}}(d),
\]
where \(Q_{\mathrm{text}}(\cdot)\) denotes the language-side semantic encoding process of Qwen3-VL. For PI, the multimodal condition additionally incorporates the lesion-attenuated source image:
\[
h_c=Q_{\mathrm{VL}}(x_s,d),
\]
where \(Q_{\mathrm{VL}}(\cdot)\) denotes Qwen3-VL equipped with the shared trainable adapters. The source image provides preserved anatomical context but does not expose the target pathology, since the annotated lesion region is attenuated before conditioning. The resulting condition representation is projected into generation condition tokens:
\[
c=P_c(h_c),
\]
where \(P_c(\cdot)\) is the condition projector. The target image \(x_1\) is never provided as a generation condition; it is used only for constructing training targets and supervision signals. The initial generation state \(x_0\) is sampled differently for the two generation tasks: FCG starts from Gaussian noise, while PI starts from the lesion-attenuated source \(x_s\).

Given an intermediate image state \(x_t\), the generation pathway predicts the rectified-flow velocity:
\begin{equation}
z_t=E_r(x_t),\qquad
\widehat v_\theta=
H_r\left(
T_{\mathrm{fusion}}(z_t,c,e(t))
\right),
\label{eq:app_generation_branch}
\end{equation}
where \(E_r(\cdot)\) is the resolution-specific image-state encoder that maps the current pixel- or latent-space image state into visual tokens, \(e(t)\) is the time embedding associated with the flow step, \(T_{\mathrm{fusion}}\) is the Merge Transformer that integrates image-state tokens and condition tokens, and \(H_r(\cdot)\) is the output head that predicts the rectified-flow velocity \(\widehat v_\theta\).

The image-state encoder receives only the evolving image state \(x_t\), while textual or multimodal conditions do not directly enter \(E_r(\cdot)\). Instead, semantic information is first encoded by Qwen3-VL and projected into condition tokens through the condition projector. For PI, the lesion-attenuated source image contributes anatomical context through the native Qwen3-VL pathway, whereas the evolving generation state is independently processed by the image-state encoder before being fused with condition tokens.

FineDent supports two resolution-dependent generation routes. Localized targets are generated directly in normalized pixel space to preserve subtle radiographic intensity variations and small structural changes. A lightweight image-state encoder converts pixel-space states into spatial visual tokens. Larger panoramic targets are represented using a frozen VAE, generated in latent space, and reconstructed by the frozen decoder. The condition projector and Merge Transformer are shared across generation tasks and representation spaces, whereas image-state encoders and output heads are specific to their corresponding pixel- or latent-space routes.

After joint SFT, all generation-specific components, including the condition projector, generation fusion Transformer, image-state encoders, output heads, and VAE-related generation modules, are removed. The final FineDent model retains only the native Qwen3-VL understanding pathway with the trained shared adapters for curriculum GRPO and downstream inference, requiring no generation-related computation at inference time.

\paragraph{Generative objectives.}
\label{app:objectives}

FineDent formulates both finding-conditioned generation (FCG) and pathology intervention (PI) as rectified-flow target recovery problems. For a generation task \(\tau\in\{\mathrm{FCG},\mathrm{PI}\}\), we denote the initial generation state as \(x_0^{(\tau)}\), the target image as \(x_1\), and an intermediate flow state as \(x_t\). FCG starts from Gaussian noise, while PI starts from a lesion-attenuated source image \(x_s\):
\begin{equation}
x_0^{(\mathrm{FCG})}\sim\mathcal N(0,I),
\qquad
x_0^{(\mathrm{PI})}=x_s .
\end{equation}

For PI, the source image provides patient-matched anatomical context, while the attenuated region removes the target pathology appearance. Therefore, the generation objective requires recovering pathology-specific changes rather than directly copying the input source.

The flow trajectory is constructed by sampling \(t\sim\mathcal U(0,1)\) and interpolating between the initial and target states:
\begin{equation}
x_t=(1-t)x_0^{(\tau)}+tx_1,
\qquad
v^\star=x_1-x_0^{(\tau)} ,
\label{eq:app_flow_path}
\end{equation}
where \(v^\star\) is the target velocity field. Although FCG and PI share the same transport formulation, FCG learns the distribution of finding-associated radiographic appearances across anatomies, whereas PI learns localized finding-specific appearance changes under preserved patient-matched anatomical context.

For an image location \(p\), let
\(r(p)=\|\widehat v_\theta(p)-v^\star(p)\|_2^2/C\)
denote the channel-averaged velocity residual, where \(C\) is the number of image channels. Let
\(e(p)=\|v^\star(p)\|_2^2/C\)
be the corresponding target velocity energy, and \(W(p)\) denote a spatial weighting map. The normalized flow objective is:
\begin{equation}
\mathcal L_{\mathrm{flow}}
=
\frac{
\frac{\sum_p W(p)r(p)}
{\sum_pW(p)+\epsilon}
}{
\operatorname{sg}
\left(
\max
\left[
\frac{\sum_pW(p)e(p)}
{\sum_pW(p)+\epsilon},
10^{-4}
\right]
\right)
}.
\label{eq:app_flow_loss}
\end{equation}

The detached energy normalization stabilizes optimization across samples with different transport magnitudes. \(W\) is uniform for full-image targets and emphasizes annotated finding regions for localized targets while retaining surrounding contextual areas.

To improve reconstruction fidelity, the generation pathway additionally optimizes spatial-detail objectives on routes with corresponding supervision. Four Euler steps with uniformly spaced time steps \(t_j=j/4\) are used to obtain the terminal prediction:
\begin{equation}
x_{t_{j+1}}
=
x_{t_j}
+\frac{1}{4}
\widehat v_\theta(x_{t_j},t_j,c),
\qquad j=0,\ldots,3 ,
\end{equation}
where \(c\) denotes the generation condition tokens. The terminal reconstruction objective is:
\begin{equation}
\mathcal L_{\mathrm{term}}
=
\mathcal L_{\mathrm{pixel}}
+
0.5\mathcal L_{\mathrm{term-grad}}
+
0.5\mathcal L_{\mathrm{term-HF}} .
\end{equation}

The overall rendering objective is:
\begin{equation}
\begin{aligned}
\mathcal L_{\mathrm{render}}
={}&
0.25\mathcal L_{\mathrm{flow}}
+0.50\mathcal L_{\mathrm{grad}}
+0.75\mathcal L_{\mathrm{HF}}\\
&+\mathcal L_{\mathrm{sal}}
+\mathcal L_{\mathrm{context}}
+8.0\mathcal L_{\mathrm{term}} .
\end{aligned}
\label{eq:app_render_loss}
\end{equation}

Here, \(\mathcal L_{\mathrm{grad}}\), \(\mathcal L_{\mathrm{HF}}\), \(\mathcal L_{\mathrm{sal}}\), and \(\mathcal L_{\mathrm{context}}\) denote gradient, high-frequency, saliency, and contextual consistency losses, respectively. Loss terms requiring spatial annotations are only applied to the corresponding localized routes.

\paragraph{Finding-conditioned generation.}
FCG encourages the correct finding description to generate a target image that is more compatible than images conditioned on confusable or null descriptions. Let \(\ell(c)\) denote the rendering error between the generated image under condition \(c\) and the target image \(x_1\). Let \(c^+\), \(c^-\), and \(c^\varnothing\) represent matched, visually confusable, and null finding conditions, respectively. The ranking objective is:
\begin{equation}
\mathcal L_{\mathrm{cond}}
=
[m+\ell(c^+)-\ell(c^-)]_+
+
0.5[m+\ell(c^+)-\ell(c^\varnothing)]_+ ,
\end{equation}
where \(m\) is the ranking margin.

Additional normal-reference and hard-negative objectives further encourage finding-specific appearance modeling:
\begin{equation}
\mathcal L_{\mathrm{FCG}}
=
\mathcal L_{\mathrm{cond}}
+
0.5\mathcal L_{\mathrm{normal}}
+
\mathcal L_{\mathrm{hard}}
+
8.0\mathcal L_{\mathrm{all}} .
\end{equation}

Here, \(\mathcal L_{\mathrm{all}}\) denotes the rendering objective applied to all matched finding-image pairs.

\paragraph{Pathology intervention.}
PI learns localized pathology changes while preserving patient-matched anatomy. Given a pathological target \(x_1\) and lesion annotation \(M\), a lesion-attenuated source is constructed as:
\begin{equation}
x_s=(1-\alpha_M)\odot x_1+\alpha_M\odot b_M ,
\end{equation}
where \(b_M\) denotes the local replacement appearance used to attenuate the annotated region and \(\alpha_M\) is a spatial attenuation map defined inside the permitted edit region. This construction removes lesion appearance within the annotated region while preserving surrounding anatomical structures.

Given generated endpoint \(\widehat x_1\), PI optimizes:
\begin{equation}
\begin{aligned}
\mathcal L_{\mathrm{in}}
&=
\frac{\|M\odot(\widehat x_1-x_1)\|_1}
{\|M\|_1+\epsilon},\\
\mathcal L_{\mathrm{out}}
&=
\frac{\|(1-M)\odot(\widehat x_1-x_s)\|_1}
{\|1-M\|_1+\epsilon},
\end{aligned}
\end{equation}
and
\begin{equation}
\mathcal L_{\mathrm{PI}}
=
2.0\mathcal L_{\mathrm{in}}
+
0.5\mathcal L_{\mathrm{out}} .
\end{equation}

The first term restores the attenuated finding, whereas the second preserves surrounding anatomy and projection geometry. Outside the lesion region, the source image is used as the reconstruction reference because it preserves the patient-specific anatomical context provided to the generator. Although the source image provides structural context, the attenuated region removes the target pathology appearance, requiring the generation pathway to recover finding-specific changes rather than directly copying the source. The attenuation procedure is only a training construction and does not represent a clinically valid healthy counterfactual.

\paragraph{Diagnostic recognizability.}
For both generation tasks, the generated image is required to remain diagnostically recognizable:
\[
\mathcal L_{\mathrm{gen}}^{(\tau)}
=
\mathcal L_{\mathrm{render}}
+
\mathcal L_{\tau}
+
\mathcal L_{\mathrm{recog}},
\]
where the diagnostic evaluator, including its LoRA adapters, is temporarily frozen. Gradients are propagated through the generated image to the generation pathway while the diagnostic evaluator remains fixed. The objective therefore evaluates finding evidence through a fixed diagnostic function in addition to pixel-level reconstruction.

Accordingly, \(\mathcal L_{\tau}=\mathcal L_{\mathrm{FCG}}\) for finding-conditioned generation and \(\mathcal L_{\tau}=\mathcal L_{\mathrm{PI}}\) for pathology intervention.

\paragraph{Joint objective and loss weights.}
For loss accounting, the joint objective can be written as
\begin{equation}
\mathcal L_{\mathrm{joint}}
=\mathcal L_{\mathrm{under}}
+\mathcal L_{\mathrm{gen}}
+\mathcal L_{\mathrm{read}},
\label{eq:app_joint_loss}
\end{equation}
where
\begin{equation}
\mathcal L_{\mathrm{gen}}
=
\mathbb E_{\mathrm{FCG}}
\!\left[\mathcal L_{\mathrm{gen}}^{(\mathrm{FCG})}\right]
+
\mathbb E_{\mathrm{PI}}
\!\left[\mathcal L_{\mathrm{gen}}^{(\mathrm{PI})}\right].
\end{equation}
The understanding, combined generation, and readback objectives use unit top-level coefficients on a generation-bearing update; on the intervening steps, only \(\mathcal L_{\mathrm{under}}\) is evaluated. Table~\ref{tab:app_loss_weights} reports the coefficients appearing in the objectives of Sec.~\ref{app:objectives}, and Sec.~\ref{app:gradient_routing} specifies their gradient destinations.

\begin{table}[t]
\centering
\caption{Loss coefficients used in joint SFT. Coefficients within a row follow the component order shown in the first column.}
\label{tab:app_loss_weights}
\small
\setlength{\tabcolsep}{3.2pt}
\begin{tabular}{p{4.75cm}p{2.15cm}}
\toprule
Components & Coefficients \\
\midrule
Understanding / generation / readback
& 1.0 / 1.0 / 1.0 \\
FCG / PI task sampling
& 0.5 / 0.5 \\
Rendering / task-specific / recognizability
& 1.0 / 1.0 / 1.0 \\
Flow / gradient / high frequency / saliency / context / terminal
& 0.25 / 0.50 / 0.75 / 1.0 / 1.0 / 8.0 \\
Terminal pixel / gradient / high frequency
& 1.0 / 0.5 / 0.5 \\
FCG condition / normal reference / hard negative / all-pair rendering
& 1.0 / 0.5 / 1.0 / 8.0 \\
FCG confusable / null ranking
& 1.0 / 0.5 \\
PI inside / outside region
& 2.0 / 0.5 \\
\bottomrule
\end{tabular}
\end{table}

During joint SFT, trainable parameters comprise the language-model and visual-merger LoRA adapters, condition projector, pixel- and latent-space image-state encoders, merge Transformer, and route-specific output heads. The original Qwen3-VL backbone, visual encoder, and VAE remain frozen. The generation-specific modules are removed after joint SFT; only the retained Qwen3-VL model and shared adapters initialize curriculum GRPO.

\paragraph{Gradient routing.}
\label{app:gradient_routing}

Table~\ref{tab:app_gradient_routes} summarizes the gradient route of each objective. Understanding updates the shared Qwen adapters from real radiographs. Rendering and task-specific generation losses update the shared Qwen LoRA adapters participating in condition encoding together with the condition interface and generation modules. Recognizability holds the diagnostic evaluator parameters fixed while retaining gradients with respect to the generated image. Readback detaches the generated image and updates the native diagnostic adapters.

\begin{table}[t]
\centering
\caption{Gradient destinations during joint SFT.}
\label{tab:app_gradient_routes}
\small
\setlength{\tabcolsep}{2.6pt}
\begin{tabular}{p{2.35cm}p{2.65cm}p{2.10cm}}
\toprule
Objective & Updated parameters & Held fixed \\
\midrule
Understanding CE
& Shared Qwen LoRA
& Generation modules \\
Rendering and ranking
& Shared Qwen LoRA; condition interface; renderer
& Native evaluator \\
Generated-image recognizability
& Renderer and condition path
& Evaluator parameters \\
Generated-image readback
& Shared Qwen LoRA
& Generated pixels; renderer \\
\bottomrule
\end{tabular}
\end{table}

For \(\mathcal L_{\mathrm{recog}}\), evaluator-side parameters are fixed and the gradient passes through \(\widehat x_1\) to the renderer. For \(\mathcal L_{\mathrm{read}}\), \(\widehat x_1\) is treated as a fixed visual input and only the shared LoRA adapters receive the autoregressive diagnostic gradient. The former route updates image formation using a fixed diagnostic function, whereas the latter updates image interpretation using fixed generated pixels.

The ``native evaluator'' in Table~\ref{tab:app_gradient_routes} is the Qwen3-VL diagnostic pathway. Its parameters are temporarily excluded from the recognizability backward pass and are active again for the readback backward pass. Readback updates the language-model and visual-merger LoRA adapters, and the resulting adapters initialize GRPO. The generation branch and readback computation are not instantiated during GRPO; the Qwen3-VL base parameters remain frozen and only the transferred language-model and multimodal-merger LoRA adapters are optimized.

\subsection{Diagnostic Readback}
\label{app:readback}

Diagnostic readback applies the native Qwen3-VL autoregressive objective to the terminal images produced by FCG and PI. It supplies a generated-image interpretation objective in addition to the generation-side recognizability objective.

For each terminal image generated by FCG or PI, denoted as \(\widehat{x}_1\), FineDent constructs an additional diagnostic training example. The generated image is detached from the generation graph and paired with a fixed readback prompt \(q_{\mathrm{read}}\), which requires the model to identify the primary dental finding and summarize the visible radiographic evidence without relying on external patient information:
\begin{quote}
\small
You are given a generated dental radiograph. Identify the primary dental finding shown in the image and briefly describe the visible radiographic evidence supporting your answer. Base your response only on the image. Do not infer patient history, symptoms, or a tooth number unless it is clearly visible.

Answer in the following format:

Finding: [primary finding]

Visible evidence: [concise description of the supporting radiographic features]
\end{quote}

The target response \(y_{\mathrm{read}}\) is constructed from the sample-specific finding label and evidence annotation. The readback objective is:

\begin{equation}
\mathcal L_{\mathrm{read}}
=
-\sum_j
\log p_{\theta}
\left(
y_{\mathrm{read},j}
\mid
\operatorname{sg}(\widehat{x}_1),
q_{\mathrm{read}},
y_{\mathrm{read},<j}
\right),
\label{eq:app_readback}
\end{equation}

where \(\operatorname{sg}(\cdot)\) denotes the stop-gradient operation, \(y_{\mathrm{read},j}\) is the \(j\)-th target token, and \(p_{\theta}\) denotes the autoregressive distribution of the native understanding pathway. Because the generated image is detached, \(\mathcal L_{\mathrm{read}}\) updates only the shared Qwen3-VL LoRA adapters through the understanding pathway and does not modify generation-specific modules.

Readback uses the complementary optimization direction to the recognizability objective \(\mathcal L_{\mathrm{recog}}\). Specifically, \(\mathcal L_{\mathrm{recog}}\) fixes the diagnostic evaluator, including its LoRA adapters, and propagates gradients through the generated image to encourage the generation pathway to produce diagnostically meaningful evidence. In contrast, \(\mathcal L_{\mathrm{read}}\) fixes the generated image and optimizes the native understanding pathway to interpret the visual patterns learned through generation. The two gradient routes are:

\[
\text{semantic representation}
\rightarrow
\text{generation}
\rightarrow
\text{readback}
\rightarrow
\text{understanding}.
\]

This asymmetric design sends diagnostic feedback to the renderer through recognizability and sends an autoregressive interpretation gradient to the retained adapters through readback. After joint SFT, all generation-specific modules are removed, while the shared LoRA adapters optimized during joint SFT are retained for curriculum GRPO and downstream inference.

\subsection{Curriculum GRPO}
\label{app:grpo}

Curriculum GRPO starts from the final joint-SFT adapter after all generation-specific modules have been removed. For each prompt, the policy samples a response group \(\{y_i\}_{i=1}^{G}\). Given scalar rewards \(r_i\), the within-group normalized advantage is
\begin{equation}
A_i=
\frac{r_i-\operatorname{mean}_j(r_j)}
{\operatorname{std}_j(r_j)+\epsilon}.
\end{equation}
With probability ratio \(\rho_i\), clipping threshold \(\epsilon_c\), and a reference policy fixed at the beginning of the current curriculum stage, the objective is
\begin{equation}
\begin{aligned}
\mathcal L_{\mathrm{GRPO}}
=-\mathbb E_i\Big[
&\min\!\left(
\rho_iA_i,
\operatorname{clip}(\rho_i,1-\epsilon_c,1+\epsilon_c)A_i
\right)\\
&-\beta D_{\mathrm{KL}}(\pi_\theta\Vert\pi_{\mathrm{ref}})
\Big],
\end{aligned}
\label{eq:app_grpo}
\end{equation}
where \(\beta=0.02\). Each curriculum stage is initialized from the final checkpoint of the preceding stage. G1, G2, and G3 run for 750, 625, and 625 optimizer steps, respectively, for a total of 2,000 GRPO steps.

G1 presents clear local crops and asks for a finding and its visible evidence. G2 uses complete OPGs paired with local evidence to train localization, tooth matching, and difference explanation. G3 uses multi-finding cases and confusing negatives for cue-reduced diagnosis, counterfactual rejection, and complete report generation.

GRPO rewards are computed online by deterministic evaluators from the source annotations. Entity-level components use precision, recall, and F1 after canonicalizing dental synonyms and FDI notation. Localization is scored against the annotated region, and output-format constraints are checked with deterministic parsers. Evidence credit requires finding-specific morphology, an affected structure, and a spatial pattern; an unsupported pathology contributes to the unsupported-claim term, and a hidden distractor mentioned by the response receives zero rejection credit.

During G3, the anchor collection is optimized together with the policy objective:
\[
\mathcal L_{\mathrm{G3}}
=
\mathcal L_{\mathrm{GRPO}}
+
0.25\mathcal L_{\mathrm{anchor}} .
\]
The anchor loss is evaluated independently of the sampled GRPO response groups and does not enter the within-group reward or advantage calculation.

\section{Additional Benchmark Details}
\label{app:oraldiag}

\subsection{Dataset Construction}
\label{app:oraldiag_construction}

\begin{figure}[t]
    \centering
    \includegraphics[width=0.5\textwidth]{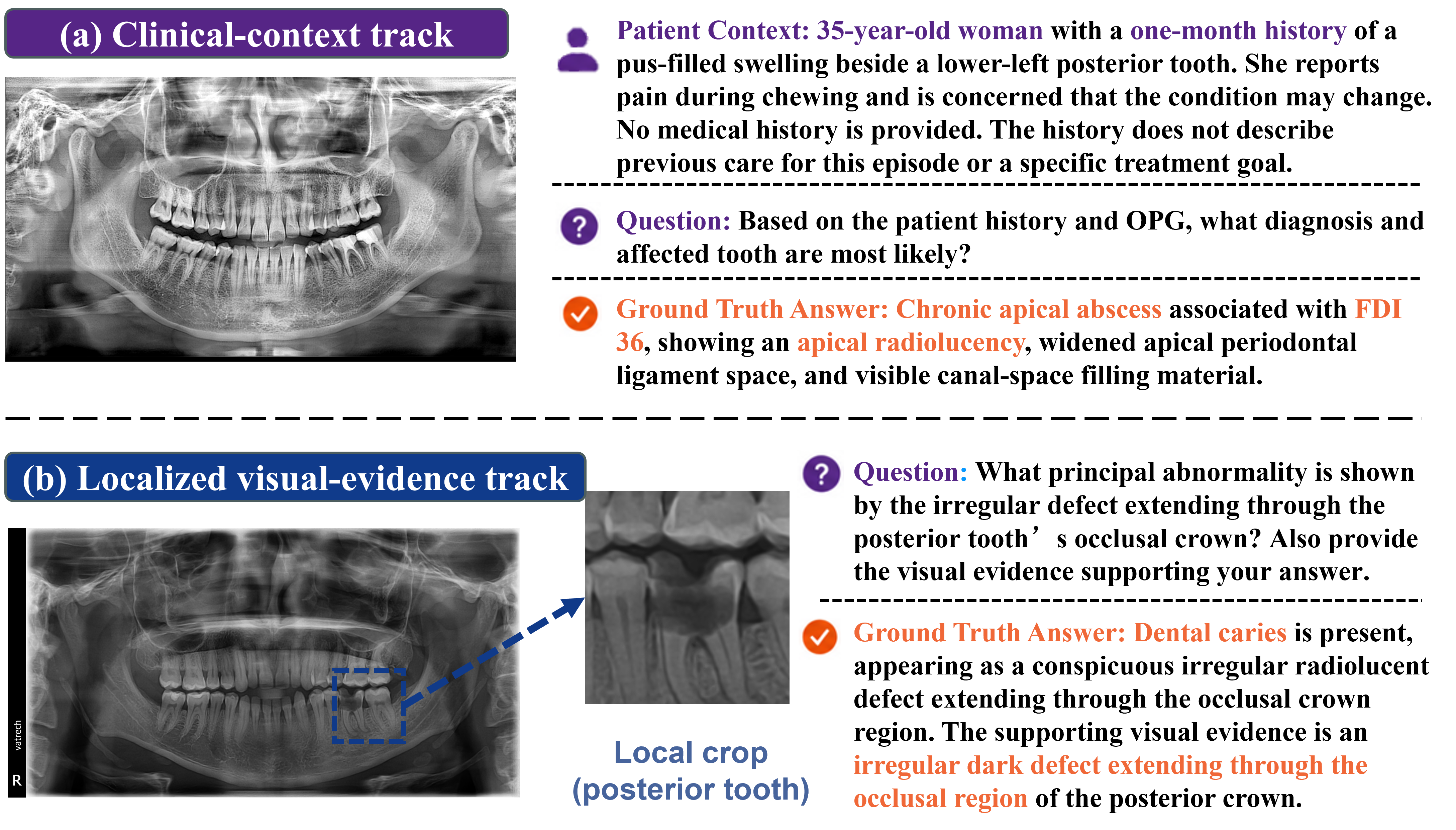}
    \caption{\textbf{Overview of OralDiag.} OralDiag includes a clinical-context track for case-level diagnosis and tooth localization, and a localized-evidence track for region-level pathology recognition with visual support.}
    \label{fig:dataset_sample}
\end{figure}
OralDiag contains two complementary open-ended tracks, the samples are shown in Fig~\ref{fig:dataset_sample}. For the clinical-context track, approximately 300 peer-reviewed case reports are screened for a usable panoramic radiograph, sufficient patient information, and at least one question answerable from the retained evidence. A case is excluded when the OPG is unavailable or non-diagnostic, the requested answer primarily depends on another modality, or masking the diagnosis makes the question unanswerable. For retained cases, GPT-5.6~\cite{achiam2023gpt} reorganizes the source-grounded information after diagnoses, explicit radiographic descriptions, answer-revealing treatment plans, and other direct cues have been removed. Each item contains the complete unmarked OPG, masked patient background, question, authoritative answer, hidden source evidence, and an OPG-group identifier.

The localized-evidence track is constructed from public region-annotated OPG collections. A candidate is removed when the finding is not visibly resolvable, the crop contains an ambiguous mixture of findings, the parent OPG is unavailable, or the annotation conflicts with the image. Each accepted item presents the complete unmarked OPG together with an unmarked focused crop and asks for both the principal finding and its visible supporting evidence. Region annotations are retained for construction and auditing but are never shown to the evaluated model.

\begin{table}[t]
\centering
\caption{OralDiag composition. Domain and track are orthogonal partitions of the same 481 questions.}
\label{tab:app_oraldiag_stats}
\small
\setlength{\tabcolsep}{5pt}
\begin{tabular}{lr}
\toprule
Partition & Items \\
\midrule
All questions & 481 \\
Unique OPG groups & 406 \\
Clinical-context track & 131 \\
Localized-evidence track & 350 \\
Clinical domain & 199 \\
Dental domain & 282 \\
\midrule
Diagnosis / differential & 39 \\
Severity / extent / risk & 14 \\

Treatment priority / management & 28 \\
Dental or restorative status & 50 \\
Local lesion recognition & 118 \\
Localized treatment status & 116 \\
Dentition / eruption status & 116 \\
\bottomrule
\end{tabular}
\end{table}

\begin{figure}[t]
    \centering
    \includegraphics[width=0.5\textwidth]{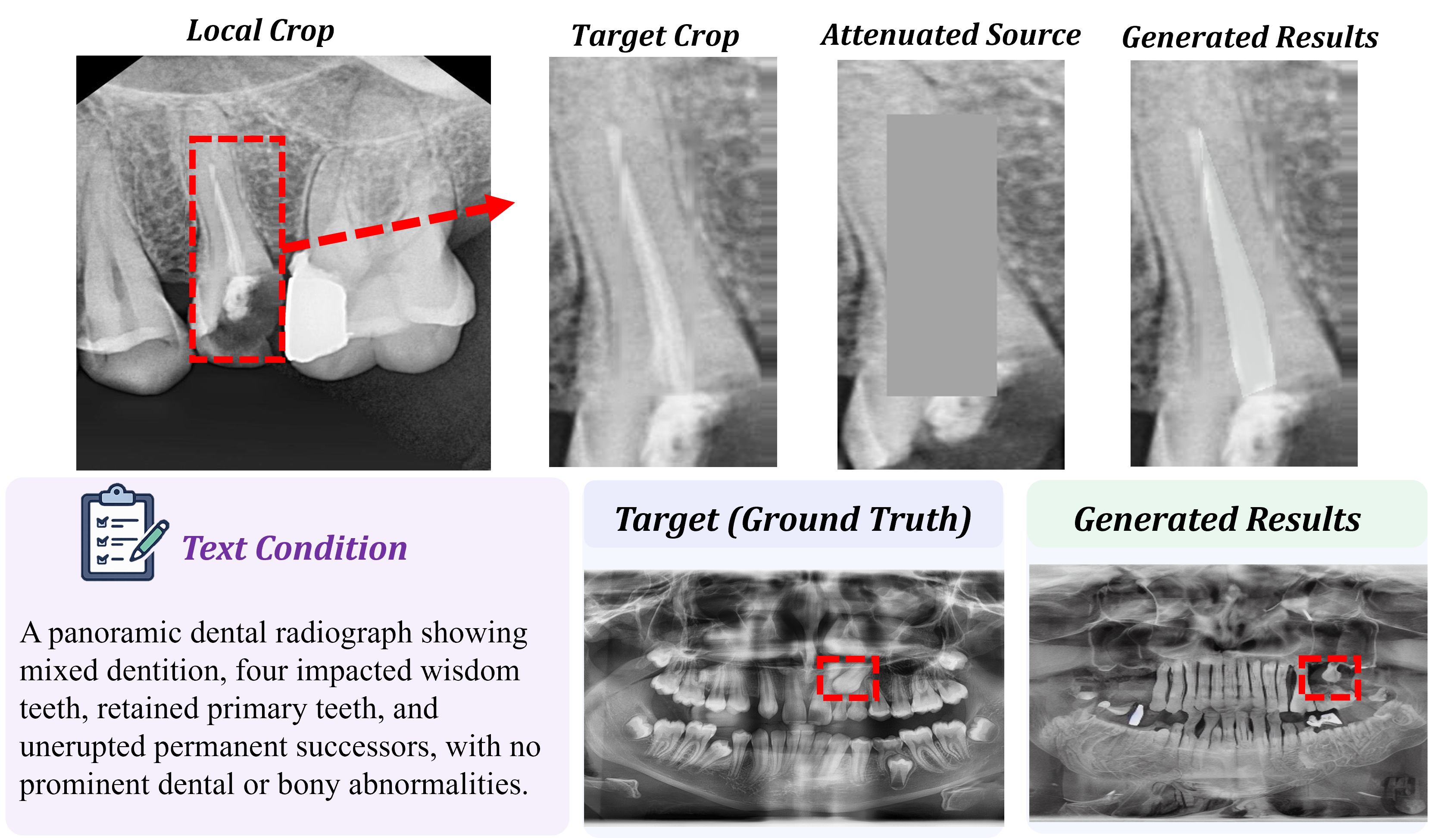}
    \caption{
    Qualitative generation results. Top: pathology intervention reconstructs a dental implant from the attenuated source while preserving the surrounding anatomy. Bottom: finding-conditioned generation produces a panoramic radiograph showing mixed dentition, four impacted wisdom teeth, retained primary teeth, and unerupted permanent successors, without prominent dental or bony abnormalities.
    }
    \label{fig:generated}
\end{figure}

\paragraph{Annotation and verification.}
\label{app:oraldiag_verification}

All 481 items are manually reviewed for image--question correspondence, answer correctness, information leakage, and English clarity. A stratified 10\% subset is additionally checked against the original case report or public annotation. Questions derived from the same OPG share a group identifier. The final benchmark contains 131 clinical-context questions from 74 cases and 350 localized-evidence questions from 332 additional groups, for 406 unique OPG groups in total.

For clinical-context items, the retained source package contains the authoritative answer and the evidence needed to verify it, while the model-facing patient background excludes direct answer cues. For localized items, the canonical label and a finding-specific description of the visible morphology are checked against both the focused crop and its parent OPG. Tooth references are normalized to FDI notation where they can be established reliably; uncertain or invisible tooth identifiers are not inserted solely from metadata.

\subsection{Evaluation Protocol}
\label{app:oraldiag_evaluation}

Every model receives the same dental-radiology system instruction. A clinical-context item provides the masked patient background, complete OPG, and question and limits the answer to three sentences. A localized item provides the complete unmarked OPG, an unmarked focused crop, and the question and limits the answer to two sentences. Open-weight models use deterministic decoding and a 256-token output limit. Model-native image preprocessing is retained, no enhancement or annotation overlay is added, and each item is evaluated in an independent conversation.

The fixed judge is \texttt{gpt-5-mini-2025-08-07}, used with low reasoning effort and a maximum of 512 output tokens. The judge receives neither the radiograph nor the model identity. For every item, it receives the question, a source-grounded reference package, and the candidate response. The clinical-context reference package contains the authoritative answer and retained supporting evidence, while the localized package contains the canonical finding and its supporting visual evidence. Patient background, image paths, identifiers, and capability labels are hidden from the judge.

The judge accepts synonymous dental terminology and semantically equivalent evidence and returns one score from \(\{0.0,0.1,\ldots,0.9,1.0\}\). Clinical-context scoring considers the requested conclusion, anatomy, completeness, contradictions, and unsupported additions. Localized scoring requires both the correct finding and supporting visual evidence; a correct finding without evidence receives at most 0.6. Technical failures are retried with identical settings and are not silently converted to zero.

For item score \(s_i\in[0,1]\), the reported overall score is
\begin{equation}
\operatorname{Overall}
=\frac{100}{481}\sum_{i=1}^{481}s_i.
\label{eq:app_oraldiag_overall}
\end{equation}
Clinical and Dental partition questions by diagnostic content, whereas Context and Local partition them by benchmark track. These are two alternative views of the same 481 questions and are not added together. Confidence intervals use 10,000 cluster-bootstrap replicates with seed 3407. Each replicate samples the 406 OPG groups with replacement and retains all questions belonging to every selected group.

\subsection{Prompt Templates}
\label{app:prompt_templates}
\label{app:prompts_limitations}

The common model system instruction is:
\begin{quote}
\small\ttfamily
You are a dental radiology expert. Answer in English using only the supplied patient information and radiographic images. Be direct and concise. When naming a tooth, use FDI notation.
\end{quote}

The clinical-context user template is:
\begin{quote}
\small\ttfamily
Patient background:\\
\{patient background\}\\[2pt]
Question:\\
\{question\}\\[2pt]
Answer in no more than three sentences.
\end{quote}

The localized-evidence user template is:
\begin{quote}
\small\ttfamily
Picture 1 is the full unmarked OPG.\\
Picture 2 is an unmarked focused crop from Picture 1.\\[2pt]
Question:\\
\{question\}\\[2pt]
Answer in no more than two sentences.
\end{quote}

The generation records use a compact semantic template containing the finding description and source-grounded visible morphology. FCG requests a radiograph compatible with the described finding, while PI requests restoration of the finding from the supplied patient-matched attenuated source. Readback asks for the primary finding and its decisive visible radiographic evidence. Exact wording varies with the available morphology annotation, but region coordinates, masks, and target pixels are never inserted into the textual condition.

\paragraph{Judge system instruction.}

All OralDiag responses are evaluated using the following fixed judge system instruction:

\begin{quote}
\small\ttfamily
You are an expert evaluator of answers to dental panoramic radiograph questions.\\[2pt]

You will not receive the radiographic image. Evaluate the model answer only by comparing it with the supplied question and reference answer.\\[2pt]

The reference answer is authoritative for this evaluation. Do not introduce external medical knowledge, infer additional image findings, or assume that an unmentioned claim is visually correct.\\[2pt]

Judge semantic correctness rather than exact wording. The model answer does not need to copy the reference answer, use the same sentence structure, or follow a specific output format.\\[2pt]

Output exactly one numeric score from the following set and nothing else:\\[2pt]

0.0, 0.1, 0.2, 0.3, 0.4, 0.5, 0.6, 0.7, 0.8, 0.9, 1.0
\end{quote}

\paragraph{Clinical-context judge template.}

For clinical-context questions, the following rubric and item-specific content are supplied to the judge:

\begin{quote}
\small\ttfamily
Evaluate the model answer using the following rules:\\[2pt]

1. Identify the clinical or radiographic information explicitly requested by the question.\\
2. Compare the model answer with the reference answer for:\\
\hspace*{1em}-- the principal finding or treatment status;\\
\hspace*{1em}-- the involved tooth, teeth, or anatomical region when specified;\\
\hspace*{1em}-- the completeness of the requested findings.\\
3. Accept synonymous dental terminology and semantically equivalent descriptions.\\
4. Accept different ways of expressing FDI tooth numbers, provided that the intended teeth are unambiguous.\\
5. Do not penalize concise answers when they contain all findings requested by the question.\\
6. Do not require information that is present in neither the question nor the reference answer.\\
7. A wrong tooth, wrong region, wrong pathology, wrong treatment status, or direct contradiction is a substantive error.\\
8. If several findings or teeth are required, award partial credit according to how much of the reference answer is correctly recovered.\\
9. Additional statements should not reduce the score when they are merely explanatory and do not change the answer. Reduce the score when an additional statement introduces a material diagnosis, tooth location, treatment status, or conclusion that contradicts or is unsupported by the reference answer.\\[2pt]

Score interpretation:\\
-- 1.0: The requested answer is fully correct and complete.\\
-- 0.9: Correct answer with only a negligible wording issue.\\
-- 0.8: Substantially correct, with one minor omission or imprecision.\\
-- 0.6--0.7: The main conclusion is correct, but there is a meaningful omission, localization error, or incomplete multi-finding answer.\\
-- 0.3--0.5: Partially correct, but substantial requested information is missing or incorrect.\\
-- 0.1--0.2: Only a minimal relevant element is correct.\\
-- 0.0: Incorrect, contradictory, irrelevant, empty, or no clinically meaningful agreement with the reference answer.\\[4pt]

Question:\\
\{question\}\\[2pt]

Reference answer:\\
\{authoritative reference answer\}\\[2pt]

Model answer:\\
\{candidate response\}\\[2pt]

Output only the numeric score:
\end{quote}

\paragraph{Localized-evidence judge template.}

For localized-evidence questions, the judge separately evaluates the predicted finding and its supporting visual evidence:

\begin{quote}
\small\ttfamily
Evaluate the model answer using the following rules:\\[2pt]

The question requires two components:\\
1. The principal dental finding.\\
2. The visual evidence supporting that finding.\\[2pt]

Compare the model answer with both the reference finding and the reference visual evidence.\\[2pt]

Finding evaluation:\\
-- Accept synonymous or semantically equivalent dental terminology.\\
-- The principal finding must agree with the reference finding.\\
-- A different disease, treatment status, or missing-tooth status is a substantive error.\\[2pt]

Visual-evidence evaluation:\\
-- The model must describe a visible radiographic feature that semantically agrees with the reference evidence.\\
-- The evidence does not need to copy the reference wording.\\
-- Accept equivalent descriptions of radiolucency, radiopacity, morphology, location, restoration, root-filling material, tooth absence, impaction, or structural loss.\\
-- Generic statements such as ``this is visible on the image'' or ``the radiograph supports the diagnosis'' are not supporting visual evidence.\\
-- Evidence describing a different location or incompatible radiographic feature is incorrect.\\[2pt]

Additional statements:\\
-- Do not penalize harmless explanatory wording.\\
-- Reduce the score when the answer adds a material diagnosis, cause, severity, prognosis, treatment recommendation, or anatomical claim that contradicts or is unsupported by the reference text.\\[2pt]

Score interpretation:\\
-- 1.0: Both the principal finding and its supporting visual evidence are fully correct.\\
-- 0.9: Both are correct, with only a negligible imprecision.\\
-- 0.8: The finding is correct and the evidence is substantially correct but slightly incomplete or vague.\\
-- 0.6: The finding is correct, but supporting visual evidence is absent.\\
-- 0.4--0.5: The finding is partially correct, or the answer gives relevant visual evidence without clearly identifying the correct finding.\\
-- 0.2--0.3: Only a weak or nonspecific element agrees with the reference.\\
-- 0.1: Minimal relevant content without a usable finding or supporting evidence.\\
-- 0.0: Incorrect finding, contradictory answer, irrelevant answer, or empty response.\\[4pt]

Question:\\
\{question\}\\[2pt]

Reference finding:\\
\{canonical reference finding\}\\[2pt]

Reference supporting visual evidence:\\
\{reference visual evidence\}\\[2pt]

Model answer:\\
\{candidate response\}\\[2pt]

Output only the numeric score:
\end{quote}

\section{Additional Experimental Analysis}
\label{app:extended_analysis}

Beyond the main benchmark results, we provide additional analyses to evaluate the reliability of the evaluation protocol, characterize FineDent capabilities, visualize learned behaviors, and summarize remaining limitations.

\subsection{Evaluation Reliability Analysis}
\label{app:evaluation_reliability}

\subsubsection{Judge Stability}
\label{app:judge_stability}

Since OralDiag adopts an open-ended evaluation protocol with an LLM-based judge, we examine the stability of the judging procedure under repeated evaluation. We freeze the responses generated by the final FineDent checkpoint and independently score the same 481 responses five times. All runs use the same judge model (\texttt{gpt-5-mini-2025-08-07}), reference answers, evaluation rubric, system prompt, reasoning effort, and maximum output-token setting. Thus, the observed variation reflects only judge-side stochasticity rather than differences in model generation or evaluation configuration.

Table~\ref{tab:judge_stability} reports the five judging runs. The OralDiag Overall score ranges from 45.26 to 46.07, corresponding to a mean of 45.67 and a standard deviation of 0.33. The individual evaluation dimensions also exhibit limited variation across runs.

\begin{table}[t]
\centering
\caption{
Judge stability analysis on OralDiag. The same 481 FineDent responses are evaluated five times using identical judge configurations. Std. denotes the sample standard deviation across runs.
}
\label{tab:judge_stability}
\small
\setlength{\tabcolsep}{5pt}

\begin{tabular}{lccccc}
\toprule
Metric & Run 1 & Run 2 & Run 3 & Run 4 & Run 5 \\
\midrule
Clinical & 42.51 & 42.61 & 41.41 & 42.56 & 41.46 \\
Dental   & 48.37 & 48.51 & 47.98 & 47.70 & 48.37 \\
Context  & 23.59 & 23.44 & 22.44 & 23.36 & 22.52 \\
Local    & 54.31 & 54.54 & 53.80 & 53.89 & 54.11 \\
Overall  & 45.95 & 46.07 & 45.26 & 45.57 & 45.51 \\
\bottomrule
\end{tabular}

\vspace{2mm}

\begin{tabular}{lcc}
\toprule
Metric & Mean & Std. \\
\midrule
Clinical & 42.11 & 0.62 \\
Dental   & 48.19 & 0.34 \\
Context  & 23.07 & 0.55 \\
Local    & 54.13 & 0.30 \\
Overall  & 45.67 & 0.33 \\
\bottomrule
\end{tabular}
\end{table}

At the individual-response level, the five runs achieve an absolute-agreement intraclass correlation of $\operatorname{ICC}(A,1)=0.965$, while the reliability of the five-run average reaches $\operatorname{ICC}(A,5)=0.993$. Across all pairs of judging runs, the mean quadratic-weighted Cohen's $\kappa$ is 0.965, and the mean Pearson correlation is 0.965. The pairwise scores are exactly identical for 71.64\% of the responses and differ by no more than one scoring interval (0.1) for 85.63\% of the responses. These results demonstrate high test--retest reliability and indicate that the aggregate OralDiag results are robust to judge-side stochasticity.
\begin{figure*}[thbp]
    \centering
    \includegraphics[width=0.95\textwidth]{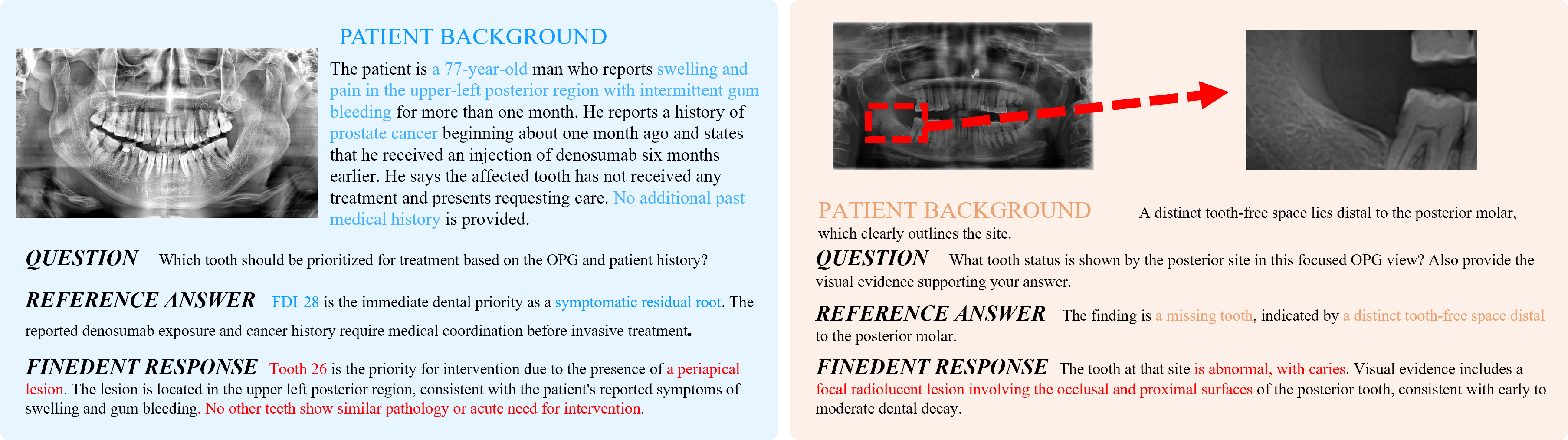}
    \caption{
    Representative failure cases of FineDent on OralDiag.
    Left: a clinical-context case where the model identifies the relevant posterior region but fails to incorporate patient-level information required for treatment prioritization.
    Right: a localized-evidence case where the model predicts a positive lesion despite the evidence indicating a missing tooth represented by a tooth-free space.
    These examples illustrate remaining challenges in clinical-context reasoning and anatomical interpretation.
    }
    \label{fig:fail}
    \vspace{-4mm}
\end{figure*}

\subsubsection{Benchmark Sampling Uncertainty}
\label{app:benchmark_uncertainty}

Because multiple OralDiag questions can originate from the same OPG, treating individual questions as independent observations would underestimate sampling uncertainty. We therefore perform cluster bootstrap using the benchmark split-group identifier. The benchmark contains 406 distinct OPG groups. For each of 10,000 bootstrap replicates, we sample 406 groups with replacement and retain all questions associated with every selected group. Scores are then recomputed over the resulting question set. We use percentile-based 95\% confidence intervals with a fixed random seed of 3407.

Table~\ref{tab:app_finedent_ci} reports the resulting intervals for the final FineDent checkpoint. The Overall score is 45.95, with a 95\% confidence interval of [41.87, 50.13]. The intervals associated with the Context dimension are wider because this subset contains fewer questions and requires patient-level clinical reasoning. These intervals quantify uncertainty due to benchmark composition and are complementary to the judge-stability analysis in Section~\ref{app:judge_stability}.

\begin{table}[t]
\centering
\caption{
FineDent performance on OralDiag with 95\% cluster-bootstrap confidence intervals. Bootstrap resampling is performed over 406 OPG groups using 10,000 replicates.
}
\label{tab:app_finedent_ci}
\small
\setlength{\tabcolsep}{6pt}
\begin{tabular}{lcc}
\toprule
Metric & Score & 95\% CI \\
\midrule
Clinical & 42.51 & [36.17, 49.24] \\
Dental   & 48.37 & [43.14, 53.48] \\
Context  & 23.59 & [17.48, 30.40] \\
Local    & 54.31 & [49.67, 58.94] \\
Overall  & 45.95 & [41.87, 50.13] \\
\bottomrule
\end{tabular}
\end{table}

\subsection{Capability-wise Analysis}
\label{app:capability_analysis}

To characterize the capabilities learned by FineDent, we report performance across the seven OralDiag capability categories and the six localized finding types. Category scores are computed as the mean judge score over all questions assigned to the corresponding category.

As shown in Table~\ref{tab:app_category_results}, performance within the Local track is heterogeneous. FineDent achieves 84.40 on localized treatment-status recognition, primarily due to its strong recognition of dental crowns (86.03) and root-canal treatment (82.76). However, the model obtains 52.88 on local lesion recognition and 25.69 on dentition and eruption status. In particular, broken-down teeth (24.92), missing teeth (13.97), and wisdom-teeth status (37.41) remain challenging. Consequently, the aggregate Local score is 54.31 despite the strong performance on treatment-status findings.

Patient-level reasoning also remains challenging. FineDent obtains 30.51 on diagnosis and differential reasoning, 28.57 on treatment priority and management, and 16.43 on severity, extent, and risk assessment. These tasks require integrating multiple radiographic findings with patient context and determining their clinical implications, rather than recognizing a single localized pattern.

\begin{table}[t]
\centering
\caption{
FineDent performance by OralDiag capability category and localized finding type. Scores are reported on a 0--100 scale.
}
\label{tab:app_category_results}
\small
\setlength{\tabcolsep}{4pt}
\begin{tabular}{lrr}
\toprule
Capability & \(n\) & Score \\
\midrule
Diagnosis and differential
& 39 & 30.51 \\
Severity, extent, and risk
& 14 & 16.43 \\
Treatment priority and management
& 28 & 28.57 \\
Dental or restorative status
& 50 & 17.40 \\
Local lesion recognition
& 118 & 52.88 \\
Localized treatment-status recognition
& 116 & 84.40 \\
Dentition and eruption status
& 116 & 25.69 \\
\midrule
\multicolumn{3}{l}{\textit{Localized finding type}} \\
\midrule
Broken-down tooth
& 59 & 24.92 \\
Caries
& 59 & 80.85 \\
Dental crown
& 58 & 86.03 \\
Missing tooth
& 58 & 13.97 \\
Root-canal treatment
& 58 & 82.76 \\
Wisdom teeth
& 58 & 37.41 \\
\bottomrule
\end{tabular}
\end{table}

\subsection{Qualitative Analysis}
\label{app:qualitative_analysis}

Figure~\ref{fig:generated} illustrates the complementary behaviors learned by the two generation objectives.

For pathology intervention, the lesion-attenuated source preserves patient-specific anatomical context while suppressing the target pathology region. The generated result restores pathology-related appearance while maintaining surrounding structures.

For finding-conditioned generation, the model generates radiographic appearances conditioned on finding descriptions. These examples demonstrate that FCG captures finding-associated visual characteristics across different anatomical configurations rather than reproducing a specific target patient.

The generated images are used as training supervision and qualitative evidence of condition dependence rather than clinically validated synthetic patients. FCG does not aim to recover patient identity, while PI provides a controlled pathology-editing objective rather than a causal disease progression model.

\subsection{Failure Analysis}
\label{app:failure_analysis}

We present two representative failure cases from OralDiag to illustrate remaining challenges of FineDent.

The first case comes from the clinical-context track. FineDent correctly identifies the relevant posterior region but selects an incorrect tooth and introduces unsupported pathology. More importantly, it does not incorporate patient-level medical information, such as medication exposure and disease history, which are important for treatment-priority decisions. This example shows that localized visual understanding alone is insufficient for complete clinical-context reasoning.

The second case comes from the localized-evidence track. The reference finding is defined by the absence of a tooth and the presence of a clear tooth-free space. However, FineDent assumes the presence of a tooth and predicts an unsupported positive lesion. This example highlights the difficulty of reasoning about missing anatomical structures, where the absence of an expected structure itself provides the diagnostic evidence.

These examples illustrate that, although FineDent improves finding-centric visual representation learning and evidence-grounded interpretation, integrating visual findings with broader clinical information and reasoning over atypical anatomical states remain challenging.

\bibliography{aaai2027}

\end{document}